\documentclass[times,review,10pt]{elsarticle}
\biboptions{sort&compress}
\usepackage{setspace}
\usepackage[font=footnotesize]{caption} 
\usepackage{placeins} 
\makeatletter\let\ps@pprintTitle\makeatother
\usepackage{amssymb,tikz}
\usetikzlibrary{calc}
\usepackage{graphicx,url}
\usepackage{amsmath}
\usepackage{amsthm}
\IfFileExists{fontawesome5.sty}{\usepackage{fontawesome5}}{\providecommand{\faIcon}[1]{\ensuremath{\ast}}} 
\usepackage{pgfplots} 
\pgfplotsset{compat=1.18} 

\usepackage{xcolor} 
\newtheorem{theorem}{Theorem}[section]
\newtheorem{lemma}[theorem]{Lemma}
\newtheorem{proposition}[theorem]{Proposition}
\newtheorem{corollary}[theorem]{Corollary}

\theoremstyle{definition}
\newtheorem{definition}[theorem]{Definition}
\newtheorem{example}{Example}[section]
\newtheorem{remark}[theorem]{Remark}
\usepackage{algorithm}
\usepackage{algpseudocode} 
\numberwithin{equation}{section}
\usepackage{cleveref}
\crefformat{equation}{(#2#1#3)}
\begin{document}
\begin{frontmatter}
\title{Lebesgue Integral-based Shape Vector Descriptors\\ with Applications to GPS-Denied UAV Localization}
\author{\footnotesize Phan Thanh An$^{1,2,3}$, Pham Thanh Huu$^{1,2,3,4,\text{\faIcon{envelope}}}$, Duong Xuan Vinh$^{3}$,\\
Anh-Dũng Tran$^{1,2,3,\text{\faIcon{envelope}}}$}

\address{$^1$Institute of Mathematical and Computational Sciences and Faculty of Applied Science, Ho Chi Minh City University of Technology, 268 Ly Thuong Kiet, Dien Hong Ward, Ho Chi Minh City, Vietnam}
\address{$^2$Department of Applied Mathematics, Faculty of Applied Science, Ho Chi Minh City University of Technology, 268 Ly Thuong Kiet, Dien Hong Ward, Ho Chi Minh City, Vietnam}
\address{$^3$Vietnam National University Ho Chi Minh City, Linh Xuan Ward, Ho Chi Minh City,  Vietnam}
\address{$^4$VNX Robotics Co., 180–182 Ly Chinh Thang Street, Nhieu Loc Ward, Ho Chi Minh City, Vietnam}
\address{$^\text{\faIcon{envelope}}$ Corresponding author}

\begin{abstract}
Map-based localization of a UAV without GPS compares a descriptor computed from
the onboard view with the descriptors of a reference map. Let
$\Omega,\mathcal{O}\subset\mathbb{R}^d$ be bounded sets, the environment and the
obstacles. At a point $x^*\in\Omega\setminus\mathcal{O}$ we define a shape
vector $W(x^*)$ whose components are Lebesgue integrals of a weight function over
the parts of a fixed partition of a neighborhood of $x^*$ that are visible from
$x^*$. Under two hypotheses, continuous observability and local Lipschitz
continuity of the visible set in the symmetric-difference measure, we prove that
$x^*\mapsto W(x^*)$ is lower semicontinuous, continuous and locally Lipschitz,
and we give $L^p$ bounds. Both hypotheses hold at every point of
$\Omega\setminus\mathcal{O}$ when $\Omega$ and $\mathcal{O}$ are finite unions
of polygons, which is the case for building maps. We also prove that refining the
partition makes the cell-averaged descriptor converge in $L^p$ to the exact shape
density, so two configurations that differ on a set of positive measure are
eventually distinguished. With a uniform weight the descriptor reduces to an
existing polygon-based descriptor, and a decaying weight separates
configurations that the uniform weight cannot. On aerial imagery near Gia Dinh
Park, Ho Chi Minh City, refining the partition reduces the average number of
matching candidates from 3.42 to 2.83 while the true building stays among the
candidates. 
\end{abstract}
\end{frontmatter}
\section{Introduction}
\label{sec:intro}

A UAV that loses GPS, because the signal is jammed, spoofed or blocked by
buildings, has to estimate its position from onboard sensors. Gyagenda et
al.~\cite{gyagenda2022review} review GNSS-independent UAV navigation under three
headings (perception, localization and motion planning) and report that about
16\% of the surveyed works give a complete navigation solution. Lateef et
al.~\cite{lateef2025gps} cover a wider set of sensors, including radio,
inertial, LiDAR, magnetic and acoustic ones, together with learning-based
methods. Lu et al.~\cite{lu2018survey} survey vision-based UAV navigation,
covering visual localization and mapping, obstacle avoidance and path planning,
and note that visual sensors are cheaper and more flexible than the laser and
radar sensors used in earlier work.

Vision-based methods are either relative or absolute. Relative methods track
motion from frame to frame, and the monocular visual--inertial estimator
VINS-Mono~\cite{qin2018vins} is one example. Their error grows with the distance
travelled unless the estimate is corrected against a reference. Li et
al.~\cite{li2025geovins} correct this drift in GeoVINS by feeding matches
against satellite orthoimagery into an MSCKF-based visual--inertial estimator:
a classify-then-retrieve place recognition step covers about 2500\,km$^2$ with
3 to 4 orders of magnitude less map memory than retrieval-based methods, runs in
43\,ms per query on an embedded computer, and gives state estimates at 25\,Hz
that were used in closed-loop flight control. Absolute methods
compare the onboard image with georeferenced data such as satellite images or
orthophotos. Couturier and Akhloufi~\cite{couturier2021review} review the
absolute methods published since 2015 and sort them into template matching,
feature-point matching, deep learning and visual odometry. Goforth and
Lucey~\cite{goforth2019gps} train deep features on satellite imagery so that
images taken in different seasons and from different viewpoints can be aligned,
and report errors below 8\,m over a low-altitude GPS-denied flight of about
1\,km. Ye et al.~\cite{ye2024coarse} first retrieve candidate regions with
statistics of line-segment directions and then match points to locate oblique
UAV images on a satellite map, with errors below 0.1\,m at a flight height of
about 200\,m.

In pattern-recognition terms, absolute localization is cross-view retrieval: a
descriptor computed from a partial observation taken from one viewpoint is
compared with a gallery of reference descriptors. Zhang et
al.~\cite{zhang2021visual} survey more than 200 works on deep-learning methods
for the related task of visual place recognition, most of them based on
convolutional networks. Zheng et al.~\cite{zheng2020university} released the
University-1652 benchmark, with synthetic drone views, satellite images and
ground photographs of 1,652 university buildings, and defined drone-view target
localization and drone navigation as retrieval tasks on it. Later papers changed
the representation. Wang et al.~\cite{wang2022each} split the feature map into
square rings around the target so that the surrounding area contributes to the
descriptor; this is close to the ring--sector partition used here. Dai et
al.~\cite{dai2024vision} collected DenseUAV, more than 27,000 paired UAV and
satellite images, for low-altitude self-positioning. Wang et
al.~\cite{wang2024muse} separate weather-dependent style information from the
features so that retrieval degrades less in rain and fog. Xu et
al.~\cite{xu2026weather} also address adverse weather; they note that globally
pooled descriptors discard fine-grained geometric information and add a local
branch and a branch of learned latent prototypes to the global one. In our
descriptor each partition cell keeps its own component, so the spatial layout
is not pooled away. 
Zeng et
al.~\cite{zeng2025cross} combine a vision transformer with a dual UNet, train
the network contrastively to match the region shared by the drone and satellite
images, and report gains of more than 4\% on University-1652 and SUES-200. These
papers evaluate their descriptors experimentally and do not analyse how the
descriptor varies when the query point moves, or whether it separates scenes
with different geometry.

Another group of methods describes the scene by its geometry. Thrun et
al.~\cite{thrun2005probabilistic} give the probabilistic framework in which such
measurements are fused. Ouyang et al.~\cite{OUYANG20241} geo-localize an
aircraft with a downward-facing camera, an altimeter, a compass and an
open-source vector map: building contours are matched through a shape-vector
correlation, a particle filter combines the matches, and the absolute error
stays below 10\,m over a 2\,km flight at 0.2\,km altitude. An et
al.~\cite{phan2025sequences} use sequences of bundles of line segments to lead
robots with a limited vision range out of blind-alley regions. An and
Dau~\cite{an2026pointfeature} integrate environmental signals against a smooth
partition of unity over directions and show that the resulting descriptor
becomes injective as the directional basis is refined; our descriptor instead
integrates a general weight over the visible part of each cell of a general
partition, and our refinement result is stated in $L^p$. Zhang et al.~\cite{zhang2014data} match
building polygons between maps of different scales by relaxation labelling with
contextual relations. In each case the vehicle computes a descriptor from what
it observes and looks it up in a database of reference descriptors, so
localization can only be as reliable as the descriptor. Polygon descriptors that
weight every unit of area equally cannot separate two configurations with the
same area distribution; Example~\ref{ex2:2D} gives such a pair. We therefore want a
descriptor that accepts a weight chosen for the application and whose continuity
and discriminating power can be proved.

In this paper we define the shape vector $W(x^*)$ at a point $x^*$ of a bounded
environment $\Omega\subset\mathbb{R}^d$. Its components are Lebesgue
integrals~\cite{royden2010real} of a weight function over the part of each cell
of a fixed partition of a neighborhood of $x^*$ that is visible from
$x^*$~\cite{Tsai2004,nguyen2026approximating}. The definition uses no
polygonal approximation and no discrete landmarks. Assuming continuous
observability and local Lipschitz continuity of the visible set, we prove that
$x^*\mapsto W(x^*)$ is lower semicontinuous, continuous and locally Lipschitz,
and we derive $L^p$ bounds from H\"older's inequality. For the discretized
descriptor we prove that refining the partition ($N\to\infty$) makes the
cell-averaged descriptor converge in $L^p$ to the exact shape density. The
proofs use Lebesgue measure and integration on $\mathbb{R}^d$, in particular the
translation invariance of Lebesgue measure and the dominated convergence theorem,
as developed by Jones~\cite{jones2001lebesgue}, and the equivalence of all norms
on a finite-dimensional space~\cite{kreyszig1989introductory}, which lets the
Lipschitz estimate for $W$ be stated in any norm on $\mathbb{R}^N$.

The definition holds in any dimension $d$. For the UAV application we take $d=2$
and partition the disc $U=B(0,R)$ into $N_r$ rings and $N_\theta$ angular
sectors. The UAV flies in $\mathbb{R}^3$, and $x^*$ is a vertex of a building
contour in the plane that contains the orthogonal projection of the UAV, so
locating $x^*$ locates the UAV. Each component $w_i(x^*)$ then reduces to a
double integral over the visible radius $V_{x^*}(\theta)$ (Section~\ref{sec:uav}). With
$f\equiv1$, and a largest ring radius not exceeding the minimum distance
between building polygons, the descriptor coincides with the polygon descriptor
of~\cite{OUYANG20241} (Example~\ref{ex1:2D-Nr}).
With the linear decay
$f_{\mathrm{decay}}(x)=\max(0,1-|x|/R)$ it separates two obstacle configurations
that the uniform weight maps to the same vector (Example~\ref{ex2:2D}). The weight is
therefore a design parameter: it decides which scenes can be told apart during
map matching.

Section~\ref{sec:related} reviews related work. Section~\ref{sec:theory} defines the shape vector and proves
lower semicontinuity, continuity, local Lipschitz continuity and $L^p$ bounds.
Section~\ref{sec:uav} shows that both hypotheses hold when $\Omega$ and the obstacles are
finite unions of polygons and reports the UAV experiments near Gia Dinh Park.
Section~\ref{Consistency} proves refinement consistency (Theorem~\ref{thm:refinement}) and the eventual
discrimination of configurations that differ on a set of positive measure,
which accounts for the trend observed in Section~\ref{sec:applications}. 
Section~\ref{sec:conclusion} concludes.

\section{Related work}
\label{sec:related}

\subsection{Shape representation and descriptors}
Integral descriptors of planar shape go back to the moment invariants of
Hu~\cite{hu1962visual}, which are weighted integrals over a region and are
invariant to translation, scaling and rotation. Khotanzad and
Hong~\cite{khotanzad1990invariant} replaced the monomial weights with orthogonal
Zernike polynomials, which reduces the redundancy between moments. Liu et
al.~\cite{liu2026hu} use Hu moments inside a convolutional network: a
moment-based filter extracts shape cues from the convolutional layers, and the
combined shape and deep features outperform handcrafted features for image
retrieval on Corel-10K and GHIM-10K. 
The weight $f$
in our descriptor has the same function, but we integrate it over the visible
part of each cell instead of the whole region. Zhang and Lu~\cite{zhang2004review}
divide shape descriptors into contour-based and region-based ones; ours is
region-based and local.

Belongie et al.~\cite{belongie2002shape} count contour points in log-polar bins
around a reference point. The ring--sector partition of Section~\ref{sec:applications} has the same geometry, but
each component integrates a weight over an area instead of counting points, and
this is what allows us to prove continuity and $L^p$ convergence. Premachandran
and Kakarala~\cite{premachandran2013perceptually} add the interior of the shape
to the shape context and report higher retrieval scores. Alajlan et
al.~\cite{alajlan2007shape} describe a contour by the areas of triangles formed
by boundary points at several scales. Both results support describing shape by
area. Ling and Jacobs~\cite{ling2007shape} replace the Euclidean distance with
the inner-distance, the length of the shortest path inside the shape. The
inner-distance and our visibility constraint both discard what cannot be reached
from the reference point, by a path inside the shape in their case and by a
straight segment in ours.

For polygons, Arkin et al.~\cite{arkin1991efficiently} define a metric based on
turning functions that can be computed efficiently. Lardeux et
al.~\cite{lardeux2021low} store contour signatures in associative arrays and
retrieve an exact match from a shape database in constant time, the same
query-against-database setting as map-based localization. Wu et
al.~\cite{wu2021deformed} match contour segments between infrared and visible
images using histograms weighted by geodesic distance; the weighting has the same
purpose as $f$, which is to keep the descriptor stable when the image source
changes. Yang et al.~\cite{yang2023multilevel} encode contour points and contour
fragments with Fisher vectors and report high accuracy on shape benchmarks, but
they do not analyse how their features change with the input, which is the
question addressed in Sections~\ref{sec:theory} and~\ref{Consistency}.

\subsection{From aerial imagery to building polygons}
The reference map in Section~\ref{sec:uav} consists of building polygons extracted from
satellite imagery. PolyR-CNN~\cite{jiao2024polyrcnn} predicts vectorized
building outlines directly, handles buildings with interior holes through
post-processing, and at inference is 2.5 times faster than PolyWorld while
scoring 15.9 AP higher on the CrowdAI dataset. The descriptor accepts any measurable region, so it
can be computed from the output of any segmentation method, and
Propositions~\ref{prop:CO} and~\ref{prop:Lip} apply when that output is polygonal.

\subsection{Visibility computation and matching}
For a point inside a simple polygon with $n$ vertices, the visible region can be
computed exactly in $O(n)$ time with the corrected version of Lee's algorithm
given by Joe and Simpson~\cite{joe1987corrections}. Polygonal obstacles make the
domain non-simple, and the algorithm then has to be extended. For general
domains, Tsai et al.~\cite{Tsai2004} compute visibility with a
level-set PDE, and Hai et al.~\cite{nguyen2026approximating} approximate it with
neural networks. Section~\ref{sec:theory} needs only the two observability hypotheses, so any of
these methods can supply $V(x^*)$. For large reference maps, the descriptors can
be indexed with approximate nearest-neighbour search such as
FLANN~\cite{muja2014scalable}, which answers a query without comparing it with
every stored descriptor.

\section{Feature extraction in a $d$-dimensional environment}
\label{sec:theory}
Throughout the paper, we assume that $\Omega \subset \mathbb{R}^d$ is bounded, $\mathcal{O} \subsetneq \Omega$, and $x^* \in \Omega \setminus \mathcal{O}$. We introduce feature extraction at $x^*$ with respect to the set of points visible from $x^*$, $V(x^*):=\operatorname{int}\{ x\in\Omega\mid \lambda x^* +(1-\lambda )x\notin\mathcal{O}\ \forall \lambda\in (0,1)\}\subset\Omega\setminus\{x^*\}$.

\begin{figure}[!ht]
\centering
\begin{tikzpicture}[line cap=round, line join=round,scale=0.75,font=\footnotesize]
\begin{scope}
    \def\blobpath{
        (0, 0) .. controls (-1.2, 1) and (-0.5, 2.2) .. (0.6, 2.6)
        .. controls (0.8, 2.7) and (1.0, 4.2) .. (2.0, 4.2)
        .. controls (3.2, 4.2) and (3.5, 2.9) .. (4.5, 2.9)
        .. controls (6.2, 2.9) and (6.8, 1.5) .. (6.0, 0.4)
        .. controls (5.2, -0.6) and (1.0, -0.8) .. (0, 0) -- cycle
    }
    
    \begin{scope}
        \clip \blobpath;
        
        \draw[black!60, line width=1.5pt] (1.0, -1) -- (1.0, 4);     
        \draw[black!60, line width=1.5pt] (3.3, -1) -- (3.4, 4);     
        \draw[black!60, line width=1.5pt] (5.0, -1) -- (4.9, 4);     
        
        \draw[black!60, line width=1.5pt] (1.0, 2.7) -- (3.37, 2.8); 
        \draw[black!60, line width=1.5pt] (1.0, 1.2) -- (3.33, 0.5); 
        \draw[black!60, line width=1.5pt] (3.35, 1.4) -- (5.0, 1.4); 
    \end{scope}
    
    \draw[black, line width=2pt] \blobpath;
    
    \node[black] at (0.2, 0.8) {$U_i$};
    
    \fill[black] (2.6, 1.5) circle (0.07) node[above]{$0$};
\end{scope}

\begin{scope}[shift={(8,-3)}]
    \def\blobpath{
        (0, 0) .. controls (-1.2, 1) and (-0.5, 2.2) .. (0.6, 2.6)
        .. controls (0.8, 2.7) and (1.0, 4.2) .. (2.0, 4.2)
        .. controls (3.2, 4.2) and (3.5, 2.9) .. (4.5, 2.9)
        .. controls (6.2, 2.9) and (6.8, 1.5) .. (6.0, 0.4)
        .. controls (5.2, -0.6) and (1.0, -0.8) .. (0, 0) -- cycle
    }
    
    \begin{scope}
        \clip \blobpath;
        
        \draw[black!60, line width=1.5pt] (1.0, -1) -- (1.0, 4);     
        \draw[black!60, line width=1.5pt] (3.3, -1) -- (3.4, 4);     
        \draw[black!60, line width=1.5pt] (5.0, -1) -- (4.9, 4);     
        
        \draw[black!60, line width=1.5pt] (1.0, 2.7) -- (3.37, 2.8); 
        \draw[black!60, line width=1.5pt] (1.0, 1.2) -- (3.33, 0.5); 
        \draw[black!60, line width=1.5pt] (3.35, 1.4) -- (5.0, 1.4); 
    \end{scope}
    
    \draw[black, line width=2pt] \blobpath;
    
    \node[black] at (0.2, 0.8) {$U_i(x^*)$};
    
    \fill[black] (2.6, 1.5) circle (0.07) node[above]{$x^*$};
\end{scope}

\draw[shift={(6,3.5)},->, thick, black] (0,0) to[out=20,in=100] (4,-1.5);
\end{tikzpicture}
\caption{The partition $\{U_i\}$ of $U$ (left) and its translated copy $\{U_i(x^*)\}$ anchored at $x^*$ (right).}
\label{fig:partition_U}
\end{figure}
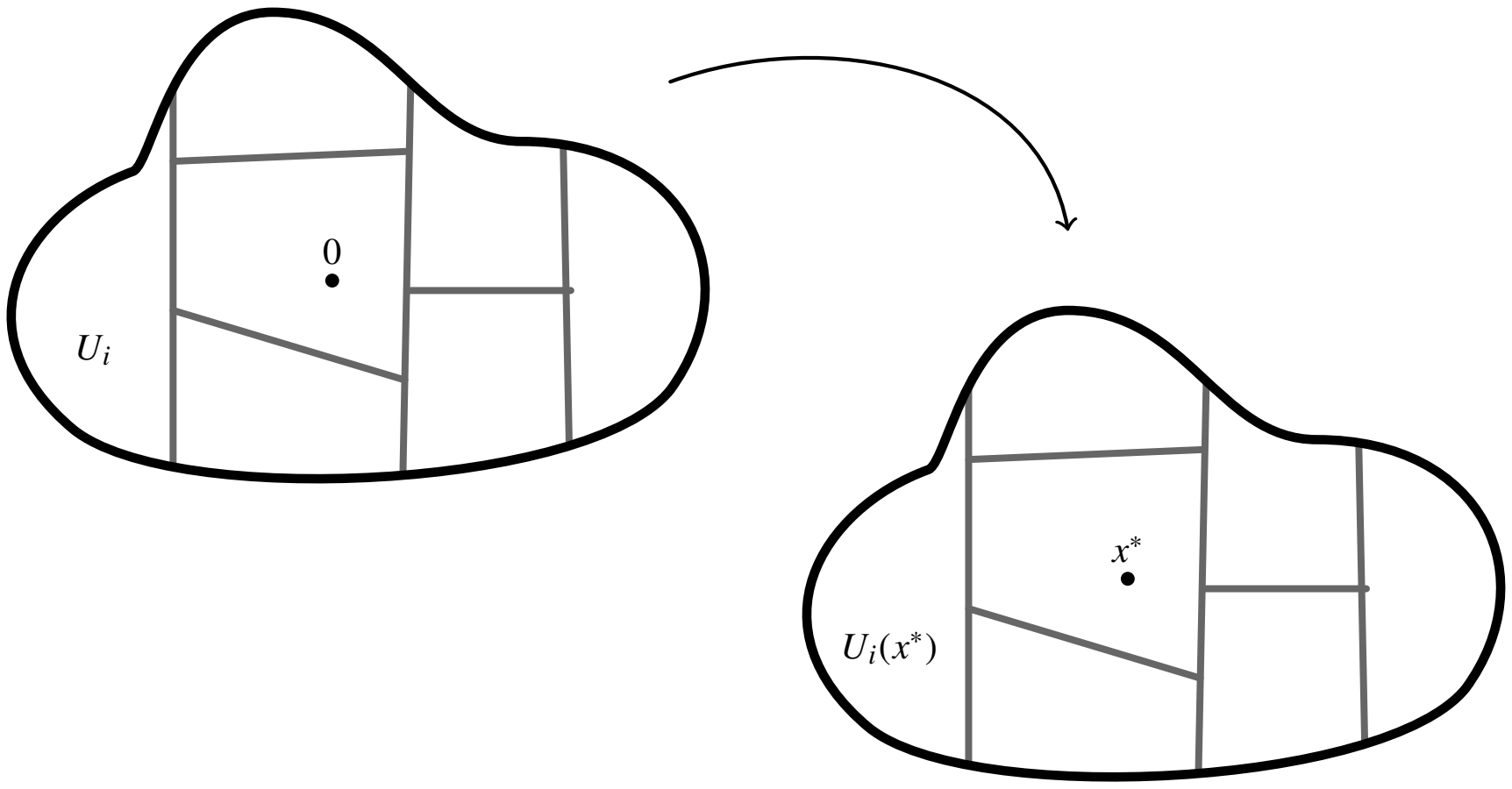

Let $U$ be an open set containing the origin $0$ and $\{U_i\}_{i=1}^N $ be a partition of $U$, as illustrated in Figure \ref{fig:partition_U}. Define
\begin{equation}
U(x^*):=x^*+ U,\qquad U_i(x^*):=x^*+U_i,\quad i=1,\dots,N.
\label{1.1}
\end{equation}
Then $U(x^*) = \bigcup_{i=1}^N U_i(x^*)$ is an open set containing $x^*$, and the partition structure of $U$ is preserved under translation. We assume $m(\partial U_i) = 0$ for all $i$, where $m$ is the Lebesgue measure on $\mathbb{R}^d$. Let $f:\mathbb{R}^d\to\mathbb{R}$ be a measurable weight function with $f\in L^{1}(\Omega-\Omega)$, $\Omega-\Omega:=\{x-y:\;x,y\in\Omega\}$, and define
\begin{equation}
f_{x^*} :\mathbb{R}^d\rightarrow \mathbb{R},\qquad f_{x^*}(x):=f(x-x^*).
\label{1.2}
\end{equation}
The feature at $x^*$ is the vector
\begin{equation}
W(x^*):= \bigl(w_1(x^*),\dots,w_N(x^*)\bigr)^{\top},\qquad w_i(x^*) := \int_{\Omega}f_{x^*}\chi_{V(x^*)\cap U_i(x^*) }\,dm,\quad i=1,\dots,N,
\label{1.3}
\end{equation}
where $\chi_{E}$ denotes the indicator function of a set $E$ ($\chi_E(x)=1$ for $x\in E$ and $0$ otherwise).

\begin{remark}
The obstacle set $\mathcal{O}$ can be interpreted in a broad sense. In practical UAV applications, $\mathcal{O}$ may include static physical obstacles, virtual obstacles induced by flight regulations, or dynamically updated exclusion regions generated by weather conditions or traffic management systems. The theoretical results established in this paper remain valid as long as the visibility set $V(x^*)$ satisfies the corresponding observability assumptions.
\end{remark}

\begin{definition}\label{def1.1}
We say that the environment is \textit{continuously observable} at $x^*\in\Omega\setminus\mathcal{O} $ if for any $\{x_n\}\subset\Omega \setminus\mathcal{O} $ with $x_n\rightarrow x^* $,
\begin{equation}
\chi_{V(x_n) }\rightarrow \chi_{V(x^*)}\quad \text{a.e. on }\Omega.
\label{1.4}
\end{equation}
\end{definition}

\begin{proposition}\label{prop2.3}
Let  $\{x_n\}\subset\Omega\setminus\mathcal{O} $ be a sequence converging to $x^*$. Assume that the continuous function $f$ is non-negative over $U$ and the environment is continuously observable at $x^*$. Then $0\leq w_i(x^*)\leq \liminf_{n\to\infty} w_i(x_n)$ for $i=1,\dots,N$.
\end{proposition}

\begin{proof}
Let $g_n:=f_{x_n}\chi_{V(x_n)\cap U_i(x_n)}\ge 0$. Since $m(\partial U_i)=0$ and $U_i(x_n)$ is a translate of $U_i$, $\chi_{U_i(x_n)}\to\chi_{U_i(x^*)}$ a.e.; together with \eqref{1.4} and the continuity of $f$ this gives $g_n\to f_{x^*}\chi_{V(x^*)\cap U_i(x^*)}$ a.e. on $\Omega$. Fatou's lemma then yields
\[
0\leq w_i(x^*) = \int_{\Omega} \lim_{n\to\infty}g_n\, dm\leq \liminf_{n\to\infty}\int_\Omega g_n\, dm=\liminf_{n\to\infty}w_i(x_n). \qedhere
\]
\end{proof}

\begin{remark}
The continuous observability condition in Proposition \ref{prop2.3} is essential. Let $\Omega =(0,1) $, $f\equiv 1 $, $U_1(x^*)=(0,1) $, $x_n\rightarrow x^*$ in $(0,1)$, $V(x^*)=(0,1)$, and let $V(x_n)=(0,1)$ for even $n$ and $V(x_n)=(0,1/2)$ for odd $n$. Then $\chi_{V(x_n)}$ does not converge a.e. to $\chi_{V(x^*)}$, $w_1(x_n)$ alternates between $1$ and $1/2$, and $1=w_1(x^*)>1/2= \liminf_{n}w_1(x_n) $.
\end{remark}

The assumption $m(\partial U_i)=0$ guarantees that $\chi_{U_i(x_n)}\to\chi_{U_i(x^*)}$ a.e. under translations.

\begin{proposition}\label{prop2.5} 
Let $\bar{\Omega}$ be compact, $\{x_n\}\subset\Omega\setminus\mathcal{O} $ be a sequence converging to $x^*$ and $f$ be Lipschitz. Assume that the environment is continuously observable at $x^*$. Then the feature function $W$ is continuous at $x^*$.
\end{proposition}

\begin{proof}
By \eqref{1.3}, $|w_i(x_n)-w_i(x^*)| \leq I_1+I_2$ with
$I_1:=\bigl|\int_\Omega (f_{x_n}-f_{x^*})\chi_{V(x_n)\cap U_i(x_n) }dm\bigr|$ and
$I_2:=\bigl|\int_\Omega f_{x^*} (\chi_{V(x_n)\cap U_i(x_n) }-\chi_{V(x^*)\cap U_i(x^*) })dm\bigr|$.
Since $|f_{x_n}(x)-f_{x^*}(x)| =|f(x-x_n)-f(x-x^*)|\leq \operatorname{Lip}(f)|x_n-x^*|$ and $m(V(x_n)\cap U_i(x_n))\le m(\Omega)<\infty$,
\begin{equation}
I_1 \leq \operatorname{Lip}(f)\,|x_n-x^*|\,m(V(x_n)\cap U_i(x_n) ) \rightarrow 0.
\label{1.5}
\end{equation}
Because $\Omega$ is bounded, \eqref{1.4} and the a.e. convergence of $\chi_{U_i(x_n)}$ imply that $\chi_{V(x_n)\cap U_i(x_n) }$ converges to $\chi_{V(x^*)\cap U_i(x^*)}$ in measure. As the difference of the two indicators takes only the values $0$ and $\pm1$, this means $m(A_n)\to0$, where $A_n:=\{ x\in\Omega: |\chi_{V(x_n)\cap U_i(x_n)}-\chi_{V(x^*)\cap U_i(x^*)}| =1 \}$. The set $\overline{\Omega}-\overline{\Omega}$ is compact (the image of $\overline{\Omega}\times \overline{\Omega}$ under subtraction), so the continuous function $f$ is bounded on it and $f_{x^*} \in L^\infty(\Omega)$. Hence
\begin{equation}
I_2 \leq \|f_{x^*}\|_{L^\infty (\Omega )}\int_\Omega\bigl|\chi_{V(x_n)\cap U_i(x_n)}-\chi_{V(x^*)\cap U_i(x^*)}\bigr|dm=\|f_{x^*}\|_{L^\infty (\Omega )}\, m(A_n)\rightarrow 0.
\label{1.6}
\end{equation}
By \eqref{1.5} and \eqref{1.6}, $w_i(x_n)\rightarrow w_i(x^*) $ for $i=1,\dots,N $, so $W(x_n)\rightarrow W(x^*) $.
\end{proof}

\begin{definition}\label{Def1.4}
The set-valued map $E_i(\cdot):=V(\cdot)\cap U_i(\cdot) $ $(i=1,\dots,N) $ is \textit{locally Lipschitz} in the symmetric difference measure $m$ at $x\in \Omega\setminus\mathcal{O} $ if there exist a neighborhood $\mathcal{V}(x)\subset \Omega\setminus\mathcal{O} $ and a number $M_x>0 $ such that $m(E_i(y)\triangle E_i(z))\leq M_x |y-z|$ for all $y,z\in\mathcal{V}(x)$, where $E_i(y)\triangle E_i(z):=(E_i(y)\setminus E_i(z))\cup (E_i(z)\setminus E_i(y)) $.
\end{definition}

\begin{proposition}\label{prop2.7}
Let $\Omega \subset \mathbb{R}^d$ be bounded, $\mathcal{O} \subsetneq \Omega$, and let $f$ be Lipschitz on $\Omega-\Omega$. Assume that the set-valued maps $E_i$ are locally Lipschitz in the symmetric difference measure $m$. Then the feature $W$ is locally Lipschitz in $\Omega \setminus \mathcal{O}$.
\end{proposition}

\begin{proof}
Fix $x^*\in\Omega\setminus \mathcal{O}$. By assumption there exist $B(x^*,r)\subset\Omega\setminus \mathcal{O}$ and constants $M_i>0$ such that $m(E_i(y)\triangle E_i(z))\le M_i|y-z|$ for all $y,z\in B(x^*,r)$. Let $y,z\in B(x^*,r)$. Adding and subtracting $f(x-z)\chi_{E_i(y)}(x)$ in $w_i(y)-w_i(z)$ gives $|w_i(y)-w_i(z)|\le I_1+I_2$, where
\[
I_1:=\Bigl|\int_\Omega \bigl(f(x-y)-f(x-z)\bigr)\chi_{E_i(y)}\,dm\Bigr|,\qquad
I_2:=\Bigl|\int_\Omega f(x-z)\bigl(\chi_{E_i(y)}-\chi_{E_i(z)}\bigr)\,dm\Bigr|.
\]
Since $|f(x-y)-f(x-z)|\le\operatorname{Lip}(f)|y-z|$, $E_i(y)\subset U(y)$ and translations preserve Lebesgue measure~\cite{jones2001lebesgue}, 
we get $I_1\le\operatorname{Lip}(f)\,m(E_i(y))\,|y-z|\le\operatorname{Lip}(f)\,m(U)\,|y-z|$. Since $x-z\in\Omega-\Omega$ and $|\chi_A-\chi_B|=\chi_{A\triangle B}$, we get $I_2\le\|f\|_{L^\infty(\Omega-\Omega)}\,m(E_i(y)\triangle E_i(z))\le M_i\|f\|_{L^\infty(\Omega-\Omega)}|y-z|$. Summing over $i$,
\[
\|W(y)-W(z)\|_1=\sum_{i=1}^N |w_i(y)-w_i(z)|\le\Bigl(N\operatorname{Lip}(f)\,m(U)+\|f\|_{L^\infty(\Omega-\Omega)}\sum_{i=1}^N M_i\Bigr)|y-z|.
\]
Thus $W$ is locally Lipschitz on $\Omega\setminus \mathcal{O}$ in the $\ell^1$ norm, and hence in any norm on $\mathbb R^N$, since all norms on a finite-dimensional space are equivalent~\cite{kreyszig1989introductory}.
\end{proof}

\begin{remark}
The local Lipschitz continuity condition of $E_i$ with respect to the symmetric difference measure is essential in Proposition \ref{prop2.7}. Consider $\Omega =(-1,1) $, $f\equiv 1 $ and $E_i(x)=(0,\sqrt{| x|}) $. Then $m(E_i(x)\triangle E_i(0))=\sqrt{|x|} $, which is not locally Lipschitz at $0$. In this case, we have $|w_i(x)-w_i(0)|=\sqrt{|x|} $, which is not locally Lipschitz at $0$.
\end{remark}

\begin{proposition} \label{Prop.2.9}
Let $\overline{\Omega}\subset\mathbb{R}^d$ be compact, $\mathcal{O}\subsetneq\Omega$, and $x^*\in\Omega\setminus \mathcal{O}$.
Since $x-x^*\in\Omega-\Omega\subset\overline\Omega-\overline\Omega$ for all $x,x^*\in\Omega$, if $f\in L^p(\overline\Omega-\overline\Omega)$ then $f_{x^*}(x):=f(x-x^*)$ is well defined a.e. on $\Omega$ and $f_{x^*}|_{\Omega}\in L^p(\Omega)$. The following hold.
\begin{enumerate}
\item[(i)] If $f\in L^p(\overline\Omega-\overline\Omega)$ and $\chi_{V(x^*)\cap U_i(x^*)}\in L^q(\Omega)$ with $1<p,q<\infty$, $\tfrac1p+\tfrac1q=1$, then $|w_i(x^*)| \le \|f_{x^*}\|_{L^p(\Omega)}\,\big(m(V(x^*)\cap U_i(x^*))\big)^{1/q}$.
\item[(ii)] If $\{x_n\}\subset\Omega\setminus \mathcal{O}$ converges to $x^*$, $f$ is Lipschitz on $\overline\Omega-\overline\Omega$, and $\chi_{V(x_n)}\to\chi_{V(x^*)}$ in $L^1(\Omega)$, then $W(x_n)\to W(x^*)$.
\end{enumerate}
\end{proposition}

\begin{proof}
(i) Write $E:=V(x^*)\cap U_i(x^*)$. By \eqref{1.3} and H\"older's inequality on $\Omega$,
$|w_i(x^*)|\le\|f_{x^*}\chi_E\|_{L^1(\Omega)}\le\|f_{x^*}\|_{L^p(\Omega)}\|\chi_E\|_{L^q(\Omega)}$, and $\|\chi_E\|_{L^q(\Omega)}=(\int_\Omega\chi_E\,dm)^{1/q}=m(E)^{1/q}$ because $\chi_E$ takes only the values $0,1$.

(ii) Fix $i$ and write $E_n:=V(x_n)\cap U_i(x_n)$, $E:=V(x^*)\cap U_i(x^*)$. Adding and subtracting $f_{x^*}\chi_{E_n}$ gives $w_i(x_n)-w_i(x^*)=J_1+J_2$ with $J_1:=\int_\Omega (f_{x_n}-f_{x^*})\chi_{E_n}\,dm$ and $J_2:=\int_\Omega f_{x^*}(\chi_{E_n}-\chi_{E})\,dm$. As $x-x_n,x-x^*\in\overline\Omega-\overline\Omega$, the Lipschitz bound gives $|J_1|\le\operatorname{Lip}(f)\,m(\Omega)\,|x_n-x^*|\to0$. The set $\overline\Omega-\overline\Omega$ is compact (the image of $\overline\Omega\times\overline\Omega$ under subtraction), so $\|f_{x^*}\|_{L^\infty(\Omega)}\le\|f\|_{L^\infty(\overline\Omega-\overline\Omega)}<\infty$ and $|J_2|\le\|f_{x^*}\|_{L^\infty(\Omega)}\int_\Omega|\chi_{E_n}-\chi_E|\,dm$. From
$\chi_{E_n}-\chi_{E}=(\chi_{V(x_n)}-\chi_{V(x^*)})\chi_{U_i(x_n)}+\chi_{V(x^*)}(\chi_{U_i(x_n)}-\chi_{U_i(x^*)})$
and $0\le\chi_{U_i(x_n)}\le1$, the first term has $L^1$ norm at most $\|\chi_{V(x_n)}-\chi_{V(x^*)}\|_{L^1(\Omega)}\to0$ by hypothesis. For the second term, $m(\partial U_i)=0$ gives $\chi_{U_i(x_n)}\to\chi_{U_i(x^*)}$ a.e. on $\Omega$ (as in Proposition~\ref{prop2.3}); these functions are bounded by $1$ and $m(\Omega)<\infty$, so dominated convergence gives $\int_\Omega|\chi_{U_i(x_n)}-\chi_{U_i(x^*)}|\,dm\to0$. Hence $J_2\to0$ and $w_i(x_n)\to w_i(x^*)$ for each $i$; since $N$ is finite, $W(x_n)\to W(x^*)$ in any norm on $\mathbb{R}^N$.
\end{proof}

\section{Application to GPS-Denied UAV Localization}
\label{sec:uav} 
\subsection{Continuous observability and local Lipschitz continuity for polygonal $\Omega, \mathcal{O}$}

Throughout, $\mathcal{O}$ is a finite union of closed polygons with vertex set
$\{v_1,\dots,v_M\}$ ($M<\infty$), $\Omega\subset\mathbb R^2$ is bounded with
$D:=\operatorname{diam}(\Omega)$, and for $x^*\in\Omega\setminus \mathcal{O}$ we write
$d_0(x^*):=\operatorname{dist}(x^*,\mathcal{O})>0$ (finite and positive since $\mathcal{O}$ is
compact and $x^*\notin \mathcal{O}$).

\begin{lemma}\label{lem:monotone}
Let $y_t=y_0+t\delta$, $t\in[0,1]$, where $\delta\neq0$, and let $v\notin\{y_t:t\in[0,1]\}$. For each $t$, let $\theta(t)$ denote a continuous oriented angle of the ray emanating from $y_t$ and passing through $v$. Then $\theta$ is monotone on $[0,1]$.
\end{lemma}

\begin{proof}
Let $r(t)=v-y_t\neq0$. There is a continuous $\theta:[0,1]\to\mathbb R$ with $r(t)=|r(t)|(\cos\theta(t),\sin\theta(t))$. Differentiating and taking the two-dimensional cross product with $r(t)$ gives $r(t)\times r'(t)=|r(t)|^2\theta'(t)$. Since $r'(t)=-\delta$ and $r(t)\times\delta=(v-y_0)\times\delta-t(\delta\times\delta)=(v-y_0)\times\delta$,
\[
\theta'(t)=-\frac{(v-y_0)\times\delta}{|r(t)|^2}.
\]
The numerator is constant and the denominator is positive, so $\theta'$ has a constant sign (possibly zero) and $\theta$ is monotone on $[0,1]$.
\end{proof}

\begin{lemma}[Core lemma: visibility flips only through a vertex]
\label{lem:core}
Fix $x^*\in\Omega\setminus \mathcal{O}$, let $r_0 := d_0(x^*)/2$, and set $\Sigma(x^*) := \bigcup_{k=1}^M \ell_k(x^*)$, where $\ell_k(x^*)$ is the line through $x^*$ and $v_k$. Then:
\begin{enumerate}
\item[(a)] For every $x \in \Omega \setminus \big(\mathcal{O} \cup \Sigma(x^*)\big)$ there exists $\rho_x \in (0, r_0]$, possibly depending on $x$, such that $y \mapsto \chi_{V(y)}(x)$ is constant on $B(x^*, \rho_x)$.
\item[(b)] For any segment $[y,z] \subset B(x^*, r_0)$ and any $x \in V(y) \triangle V(z)$, there exist $k \in \{1, \dots, M\}$ and $t \in [0,1]$ such that $x$, $v_k$, and $y_t := (1-t)y + tz$ are collinear, with $v_k$ between $y_t$ and $x$.
\end{enumerate}
\end{lemma}

\begin{proof}
(b) Let $y, z \in B(x^*, r_0)$, so $y_t\in B(x^*, r_0)$ by convexity, and set $\varphi(t) := \chi_{V(y_t)}(x) = \mathbb{1}\{(y_t, x) \cap \mathcal{O} = \emptyset\}$. If $x \notin \mathcal{O}$ and $(y_{t_0}, x) \cap \mathcal{O} = \emptyset$ for some $t_0$, then $\operatorname{dist}([y_{t_0}, x], \mathcal{O}) > 0$ because $\mathcal{O}$ is compact. For a fixed vertex $v_k$, collinearity of $x$, $v_k$, $y_t$ with $v_k$ between $y_t$ and $x$ holds for at most one $t \in [0,1]$, except in degenerate configurations where it holds on an interval of $t$ on which the visibility status is constant (the segment $[y_t, x]$ touches $\mathcal{O}$ only at $v_k$ without crossing its interior). Since $\partial \mathcal{O}$ is a finite union of segments, a change of $\varphi$ at $t_0$ can occur only if $[y_{t_0}, x]$ meets $\partial \mathcal{O}$ either (i) transversally at an interior point of an edge, in which case $\varphi \equiv 0$ on both sides of $t_0$ and no flip occurs, or (ii) at a vertex $v_k$, the only point of $\partial \mathcal{O}$ where the side of $\mathcal{O}$ visited by $[y_t, x]$ can change. Hence every flip forces collinearity of $x$, some $v_k$ and some $y_{t_0} \in [y,z]$, with $v_k$ between $y_{t_0}$ and $x$.

(a) Fix $x \in \Omega \setminus (\mathcal{O} \cup \Sigma(x^*))$ and suppose no such $\rho_x$ exists. Then there are $z_n \in B(x^*, r_0)$, $z_n \to x^*$, with $\chi_{V(z_n)}(x) \neq \chi_{V(x^*)}(x)$ for every $n$. Applying (b) to $[x^*, z_n]$ gives $k_n$ and $y^{(n)} \in [x^*, z_n]$ such that $x$, $v_{k_n}$, $y^{(n)}$ are collinear. Since there are finitely many vertices, after passing to a subsequence $k_n \equiv k$; moreover $|y^{(n)} - x^*| \le |z_n - x^*| \to 0$. Collinearity means $x - v_k = \lambda_n (y^{(n)} - v_k)$ for some $\lambda_n \in \mathbb{R}$. As $x \ne v_k$ and $y^{(n)} - v_k \to x^* - v_k \ne 0$, the sequence $\lambda_n$ is bounded and, along a further subsequence, $\lambda_n\to\lambda\in\mathbb R$ with $x - v_k = \lambda (x^* - v_k)$. Thus $x \in \ell_k(x^*) \subset \Sigma(x^*)$, a contradiction.
\end{proof}

\begin{proposition}[Continuous observability]\label{prop:CO}
If $\mathcal{O}$ is a finite union of polygons, the environment is continuously observable (Definition~\ref{def1.1}) at every $x^*\in\Omega\setminus \mathcal{O}$.
\end{proposition}

\begin{proof}
$\Sigma(x^*)$ is a finite union of $M$ lines, so $m(\Sigma(x^*)\cap\Omega)=0$. By Lemma \ref{lem:core}(a), for every $x$ in the full-measure set $\Omega\setminus(\mathcal{O}\cup\Sigma(x^*))$ there is $\rho_x>0$ with $y\mapsto\chi_{V(y)}(x)$ constant on $B(x^*,\rho_x)$. For $x_n\to x^*$ we have $|x_n-x^*|<\rho_x$ eventually, so $\chi_{V(x_n)}(x)=\chi_{V(x^*)}(x)$ for large $n$. Hence $\chi_{V(x_n)}\to\chi_{V(x^*)}$ a.e. on $\Omega$.
\end{proof}

\begin{proposition}[Local Lipschitz continuity of $V(\cdot)$]\label{prop:Lip}
If $\mathcal{O}$ is a finite union of polygons, then for every $x^*\in\Omega\setminus \mathcal{O}$,
$m\big(V(y)\triangle V(z)\big)\le C_1|y-z|$ for all $y,z\in B\big(x^*,d_0(x^*)/2\big)$, with $C_1=2M\pi D^2/d_0(x^*)$, where $M$ is the number of vertices of $\mathcal{O}$ and $D := \mathrm{diam}(\Omega)$.
\end{proposition}

\begin{proof}
Let $r_0:=d_0(x^*)/2$ and $y,z\in B(x^*,r_0)$. For every vertex $v_k$ and $t\in[0,1]$, $|y_t-v_k|\ge \operatorname{dist}(x^*,v_k)-|y_t-x^*|\ge d_0(x^*)-r_0=r_0$. By Lemma \ref{lem:core}, every $x\in V(y)\triangle V(z)$ has the form $x=v_k+s\,u_t$ with $k\in\{1,\dots,M\}$, $t\in[0,1]$, $s\in[0,D]$ and $u_t:=(v_k-y_t)/|v_k-y_t|$. The elementary estimate $|a/|a|-b/|b||\le 2|a-b|/\min(|a|,|b|)$ with $a=v_k-y$, $b=v_k-z$ gives $|u_0-u_1|\le 2|y-z|/r_0$. By Lemma~\ref{lem:monotone}, $u_t$ moves monotonically in angle between $u_0$ and $u_1$, so the directions $u_t$ subtend an angle $\theta_k\le \pi|u_0-u_1|\le 2\pi|y-z|/r_0$. Thus $x$ lies in a circular wedge of radius $D$ and angle $\theta_k$ at $v_k$, of area at most $\tfrac12 D^2\theta_k\le \pi D^2|y-z|/r_0$. Summing over the $M$ vertices gives $m(V(y)\triangle V(z))\le M\pi D^2|y-z|/r_0 = 2M\pi D^2|y-z|/d_0(x^*)$.
\end{proof}

\begin{lemma}[Auxiliary area bound for $C^1$ maps]
\label{lem:jacobian-bound}
Let $\Phi:[0,\ell]\times[0,1]\to\mathbb{R}^2$ be of class $C^1$. Then $m\big(\Phi([0,\ell]\times[0,1])\big)\le \int_0^{\ell}\int_0^{1} |\det D\Phi(s,t)|\,dt\,ds$.
\end{lemma}

\begin{proof}
Partition $[0,\ell]\times[0,1]$ into $N^2$ closed rectangles $R_{k,i}$ of size $\ell/N\times 1/N$ with lower-left corners $(s_k,t_i)$. By uniform continuity of $D\Phi$ there is $\omega(N)\to 0$ with $\|D\Phi(s,t)-D\Phi(s_k,t_i)\|\le\omega(N)$ on $R_{k,i}$. By the mean value inequality, $\Phi$ differs on $R_{k,i}$ from the affine map $A_{k,i}(s,t):=\Phi(s_k,t_i)+D\Phi(s_k,t_i)(s-s_k,t-t_i)$ by at most $\omega(N)\,\mathrm{diam}(R_{k,i})$. Hence $\Phi(R_{k,i})$ lies in the $\omega(N)\mathrm{diam}(R_{k,i})$-neighborhood of the parallelogram $A_{k,i}(R_{k,i})$, whose area is $|\det D\Phi(s_k,t_i)|\,m(R_{k,i})$; the neighborhood adds at most $C\,\omega(N)\,\mathrm{diam}(R_{k,i})$ times a perimeter bound, which is $o(1/N^2)$ uniformly in $k,i$ since $\mathrm{diam}(R_{k,i})=O(1/N)$. Summing over the $N^2$ rectangles, $m(\Phi([0,\ell]\times[0,1]))\le \sum_{k,i} |\det D\Phi(s_k,t_i)|\, m(R_{k,i}) + o(1)$, and the Riemann sum converges to $\int_0^\ell\int_0^1|\det D\Phi|\,dt\,ds$ as $N\to\infty$.
\end{proof}

\begin{lemma}[Translation estimate for finite-perimeter cells]
\label{lem:translation-perimeter}
Let $U\subset\mathbb{R}^2$ be bounded and Lebesgue measurable, and suppose $\partial U$ is a finite union of arcs $e_1,\dots,e_L$, each parametrized by arc length as a $C^1$ map $e_j:[0,\ell_j]\to\mathbb{R}^2$ with unit tangent $\tau_j(s)=e_j'(s)$ and unit normal $n_j(s)\perp\tau_j(s)$, except possibly at finitely many corners (this covers polygons and the ring-sector cells of Section~\ref{sec:applications}, whether $U$ is open, closed, or neither). Let $P:=\sum_{j=1}^L \ell_j$. Then $m\big(U\triangle(U+v)\big) \le P\,|v|$ for every $v\in\mathbb{R}^2$.
\end{lemma}

\begin{proof}
Step 1. Let $\Phi_j(s,t):=e_j(s)+tv$ on $[0,\ell_j]\times[0,1]$ and $\mathrm{Sw}(e_j,v):=\Phi_j([0,\ell_j]\times[0,1])$. The columns of $D\Phi_j$ are $\tau_j(s)$ and $v$, so $|\det D\Phi_j|=|\tau_j(s)\times v|=|v\cdot n_j(s)|$, and Lemma~\ref{lem:jacobian-bound} gives
\[
m\big(\mathrm{Sw}(e_j,v)\big) \le \int_0^{\ell_j} |v\cdot n_j(s)|\,ds \le \ell_j\,|v|. \tag{1}
\]
For a straight edge this is the parallelogram area $\ell_j|v\cdot n_j|$.

Step 2. Let $x\in U\setminus(U+v)$, i.e. $x\in U$ and $x-v\notin U$. Since $m(\partial U)=0$, we may discard the null set where $x-v\in\partial U$, so $x-v\notin\overline U$. For $\gamma(t):=x-tv$, the set $S:=\{t\in[0,1]:\gamma(t)\in\overline U\}$ is closed, contains $0$ and not $1$, so $t_0:=\max S<1$ exists. Since $\gamma(t)\notin\overline U$ for $t>t_0$, the point $\gamma(t_0)$ is not interior to $U$; hence $\gamma(t_0)\in\overline U\setminus\mathrm{int}(U)=\partial U$, i.e. $\gamma(t_0)=e_j(s_0)$ for some $j,s_0$, and $x=e_j(s_0)+t_0v\in\mathrm{Sw}(e_j,v)$. This uses only $\mathrm{int}(U)$ and $\overline U$. Thus $U\setminus(U+v)\subset\bigcup_{j}\mathrm{Sw}(e_j,v)$ up to a null set.

Step 3. At $p=\gamma(t_0)=e_j(s_0)$ the path exits $\overline U$ moving in direction $-v$, so $v\cdot n_j(s_0)\le0$ for the outward normal $n_j$. Restricting (1) to this sign gives $m(U\setminus(U+v))\le \sum_{j}\int_0^{\ell_j} (v\cdot n_j)^-\,ds$. For $x\in(U+v)\setminus U$ the path enters $\overline U$, which forces $v\cdot n_j(s_0)\ge0$ and $m((U+v)\setminus U)\le \sum_{j}\int_0^{\ell_j} (v\cdot n_j)^+\,ds$. Since the positive and negative parts are never both nonzero, adding the two bounds and using (1),
\[
m\big(U\triangle(U+v)\big) \le \sum_{j=1}^L\int_0^{\ell_j}|v\cdot n_j(s)|\,ds\le P\,|v|,
\]
for straight and curved boundary components alike.
\end{proof}

\begin{corollary}[Local Lipschitz continuity of $E_i(\cdot)$] \label{cor:Ei}
Suppose in addition that each cell $U_i$ has rectifiable boundary of finite length $P_i<\infty$ (as for the ring-sector cells of Section~\ref{sec:applications}). Then, for every $x^*\in\Omega\setminus \mathcal{O}$, the set-valued map $E_i(\cdot)=V(\cdot)\cap U_i(\cdot)$ is locally Lipschitz at $x^*$ in the symmetric-difference measure, with constant $M_{x^*}=2M\pi D^2/d_0(x^*)+P_i$.
\end{corollary}

\begin{proof}
Translation is a measure-preserving isometry~\cite{jones2001lebesgue},
{} so $U_i(y)\triangle U_i(z)$ is a translate of $U_i \triangle (U_i+(y-z))$, and Lemma \ref{lem:translation-perimeter} gives $m(U_i(y)\triangle U_i(z)) \le P_i|y-z|$. Since $(A\cap B)\triangle(A'\cap B')\subset(A\triangle A')\cup(B\triangle B')$, Proposition~\ref{prop:Lip} yields $m(E_i(y)\triangle E_i(z))\le m(V(y)\triangle V(z)) + m(U_i(y)\triangle U_i(z))\le (2M\pi D^2/d_0(x^*) + P_i)|y-z|$ for all $y,z\in B(x^*, d_0(x^*)/2)$.
\end{proof}

\begin{remark}
Propositions~\ref{prop:CO} and~\ref{prop:Lip}, together with Corollary~\ref{cor:Ei}, apply at every $x^*\in\Omega\setminus \mathcal{O}$ whenever $\Omega$ and $\mathcal{O}$ are finite unions of polygons and each cell $U_i$ has rectifiable boundary, which is the setting of Examples \ref{ex2:2D}--\ref{ex3.3}. They connect the abstract hypotheses of Section~\ref{sec:theory} (Definitions~\ref{def1.1} and~\ref{Def1.4}) with the UAV application of Section~\ref{sec:uav}: Proposition~\ref{prop:CO} verifies Definition~\ref{def1.1} for Proposition~\ref{prop2.3}, and together with Lipschitz $f$ the hypotheses of Proposition~\ref{prop2.5}; Corollary~\ref{cor:Ei} verifies Definition~\ref{Def1.4} for Proposition~\ref{prop2.7}. Hence Propositions~\ref{prop2.3}, \ref{prop2.5} and~\ref{prop2.7} apply directly
.
\end{remark}

\subsection{Illustrative Examples in GPS-Denied UAV Localization}
\label{sec:applications}
The proposed shape vector is intended to serve as a compact descriptor for map matching in GPS-denied UAV localization.  
A UAV is in $\mathbb{R}^3$ and $x^*$ is a vertex of the polygonal building on the plane that is nearest to the point obtained by orthogonally projecting the UAV onto the plane. 
A local sensor observation is given, the visible region is extracted and divided into radial and angular cells, from which the descriptor $W(x^*)$ is computed. The resulting descriptor is then matched against a reference map or a database of precomputed descriptors to estimate the UAV position. We define $\Omega$ based on the reference map. 

Throughout   this subsection, consider $U=B(0,R)$ with $R>0$. We partition $U$ into $N_r$ concentric rings and $N_\theta$ angular sectors, where $N_r, N_\theta \in \mathbb{N}^*$. The total number of partitions is $N = N_r N_\theta$. 
Put $R_k = kR/N_r$ ($k=0,\dots,N_r$) and $\theta_\ell = 2\pi\ell/N_\theta$ ($\ell=0,\dots,N_\theta$). For $i\in\{1,\dots,N\}$ let $k = \lceil i/N_\theta \rceil$, $j = ((i-1)\bmod N_\theta) + 1$, and
$U_i := \{ x\in\mathbb{R}^2 : R_{k-1}\le |x|<R_k,\ \arg(x)\in[\theta_{j-1},\theta_j)\}$ with $\arg(x)\in[0,2\pi)$. Then $\{U_i\}_{i=1}^{N}$ is a partition of $U$.

\begin{example}\label{ex2:2D}
Let \(\Omega\subset\mathbb{R}^2\) be a bounded set, and let \(R>0\) such that $U\subset\Omega$, \(x^*=(0,0)\), \(N_r=3\), and \(N_\theta=8\). 

We consider $\mathcal{O}\in\{\mathcal{O}_1, \mathcal{O}_2\}$ (Figure \ref{fig:analytical_ex2}), where $\mathcal O_\ell = \{ (r\cos\theta,r\sin\theta) : \rho_\ell\le r\le R,\ |\theta-\theta_0|\le \alpha_\ell/2 \}$, $\ell \in \{1,2\}$.
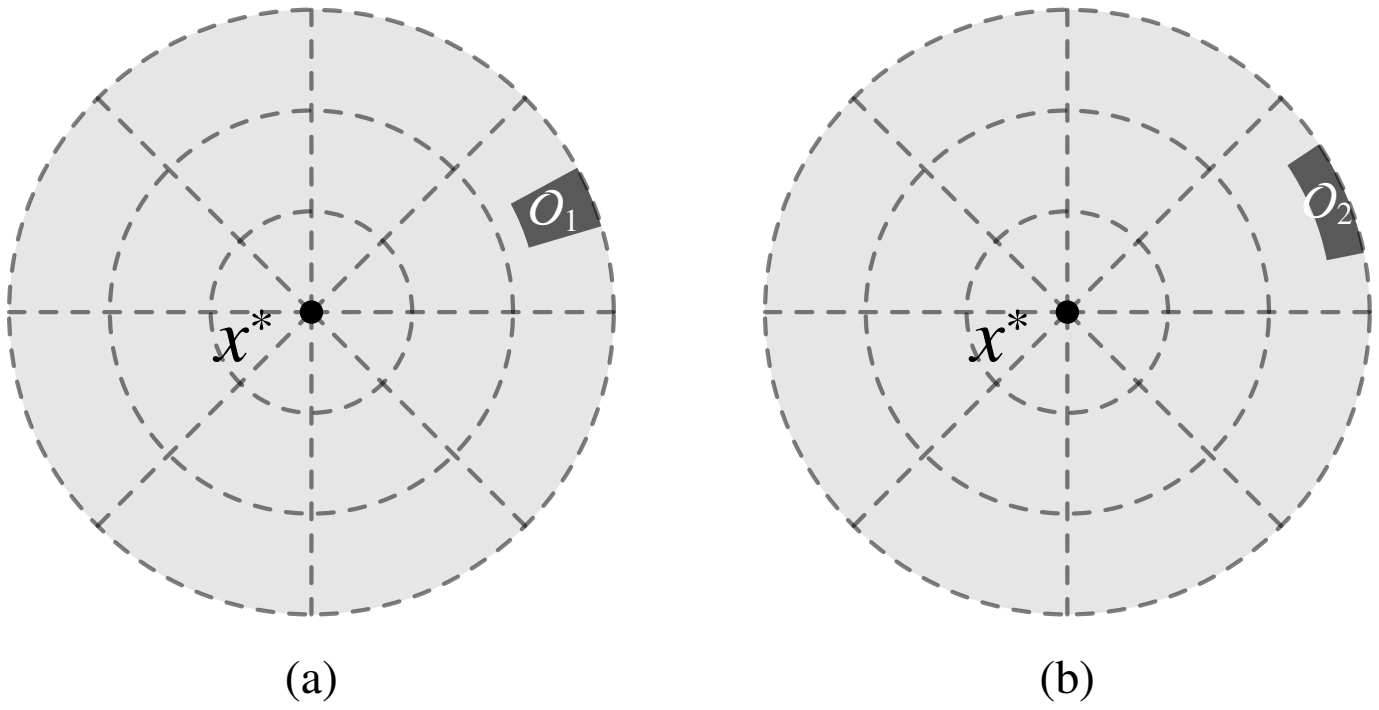
\begin{figure}[!h]
\centering
\begin{tikzpicture}[scale=1.0, line cap=round, line join=round]

\def\R{2.0}
\pgfmathsetmacro{\Rone}{\R/3}
\pgfmathsetmacro{\Rtwo}{2*\R/3}

\def\thetac{22.5}

\def\rhoa{1.50}
\def\alphaa{12.0} 

\def\rhob{1.75}
\pgfmathsetmacro{\alphab}{\alphaa*(\R*\R-\rhoa*\rhoa)/(\R*\R-\rhob*\rhob)}

\pgfmathsetmacro{\aLa}{\thetac-\alphaa/2}
\pgfmathsetmacro{\aRa}{\thetac+\alphaa/2}
\pgfmathsetmacro{\aLb}{\thetac-\alphab/2}
\pgfmathsetmacro{\aRb}{\thetac+\alphab/2}

\def\drawpartition{
    \foreach \r in {\Rone,\Rtwo,\R}
        {\draw[black, dashed, opacity=0.5, thick] (O) circle (\r);}
    \foreach \ang in {0,45,...,315}
        {\draw[black, dashed, opacity=0.5, thick] (O) -- (\ang:\R);}
    \filldraw[black] (O) circle (2pt)
        node[anchor=north east, shift={(-3pt,4pt)}, font=\Large\bfseries] {$x^*$};
}

\begin{scope}
    \coordinate (O) at (0,0);

    \fill[gray!20] (O) circle (\R);

    \fill[black!65]
        (\aLa:\rhoa) -- (\aLa:\R)
        arc (\aLa:\aRa:\R)
        -- (\aRa:\rhoa)
        arc (\aRa:\aLa:\rhoa)
        -- cycle;

    \drawpartition

    \node[text=white, font=\small\bfseries]
        at (\thetac:{(\rhoa+\R)/2}) {$\mathcal{O}_1$};

    \node[below, font=\small] at (0,-\R-0.18) {(a)};
\end{scope}

\begin{scope}[shift={(5,0)}]
    \coordinate (O) at (0,0);

    \fill[gray!20] (O) circle (\R);

    \fill[black!65]
        (\aLb:\rhob) -- (\aLb:\R)
        arc (\aLb:\aRb:\R)
        -- (\aRb:\rhob)
        arc (\aRb:\aLb:\rhob)
        -- cycle;

    \drawpartition

    \node[text=white, font=\small\bfseries]
        at (\thetac:{(\rhob+\R)/2}) {$\mathcal{O}_2$};

    \node[below, font=\small] at (0,-\R-0.18) {(b)};
\end{scope}

\end{tikzpicture}
\caption{Partition \(\{U_i\}_{i=1}^{24}\) of \(U=B(0,R)\) and the visible set \(V(x^*)\) from \(x^*=(0,0)\) for two obstacle configurations in \(U_{17}\).}
\label{fig:analytical_ex2}
\end{figure}

Let $V_{x^*}(\theta) := \sup \{ r \ge 0 : x^* + \rho (\cos\theta, \sin\theta) \in \Omega \setminus \mathcal{O}\ \forall \rho \in (0, r) \}$ be the visibility radius from $x^*$ in direction $\theta \in [0, 2\pi)$. With $x = x^* + (r\cos\theta, r\sin\theta)$, \eqref{1.3} becomes
\begin{equation}
    w_i(x^*) = \int_{\theta_{j-1}}^{\theta_j} \int_{\min(R_{k-1}, V_{x^*}(\theta))}^{\min(R_k, V_{x^*}(\theta))} f(r\cos\theta, r\sin\theta)\, r \,dr \,d\theta.
    \label{eq:apps}
\end{equation}
Choose $\theta_0=\pi/8$, $\rho_1=3R/4$, $\rho_2=7R/8$, $\alpha_1=\pi/15$ and $\alpha_2 = \alpha_1(R^2-\rho_1^2)/(R^2-\rho_2^2) = 28\pi/225$. Then $\mathcal O_1,\mathcal O_2\subset U_{17} = \{ (r\cos\theta,r\sin\theta) : 2R/3\le r<R,\ 0\le \theta<\pi/4 \}$ (Figure \ref{fig:analytical_ex2}). We write $W(x^*;f,\mathcal O)$ to show the dependence on $f$ and $\mathcal O$. Since $\mathcal O_1, \mathcal O_2$ occupy angular sub-arcs of the single cell $U_{17}$ and $\tfrac12\alpha_1(R^2-\rho_1^2) = \tfrac12\alpha_2(R^2-\rho_2^2)$, the areas removed from $U_{17}$ coincide, so \eqref{eq:apps} with $f \equiv 1$ gives $w_{17}(x^*;1,\mathcal O_1) = w_{17}(x^*;1,\mathcal O_2)$; the other components coincide because $V(x^*)\cap U_i(x^*)$ is unchanged for $i\ne 17$. Hence $W(x^*;1,\mathcal O_1)=W(x^*;1,\mathcal O_2)$, and, when $R$ does not exceed the minimum distance between building polygons, $W(x^*;1,\mathcal O_\ell)$ is the polygon-based feature of \cite{OUYANG20241} (see Example~\ref{ex1:2D-Nr}). 
Now let $f_{\mathrm{decay}}(x) := \max(0, 1 - |x|/R)$, with $|\cdot|$ the Euclidean norm. Since $\rho_1 \ne \rho_2$, the two obstacles lie at radial distances where $f_{\mathrm{decay}}$ takes different values, so $\int_{\mathcal O_1} f_{\mathrm{decay}}\,dm \ne \int_{\mathcal O_2} f_{\mathrm{decay}}\,dm$ despite equal area, and $W(x^*;f_{\mathrm{decay}},\mathcal O_1) \ne W(x^*;f_{\mathrm{decay}},\mathcal O_2)$.
\end{example}

From the perspective of localization, this example illustrates that the proposed formulation has the potential to reduce descriptor ambiguity and improve map-matching performance in cluttered or geometrically symmetric environments. We now consider the polygon-based feature extraction scheme proposed in \cite{OUYANG20241}.

\begin{example}\label{ex1:2D-Nr} 
Suppose that the reference map for the UAV represents the observation area. Let $\Omega$  be the union of finitely many pairwise disjoint building polygons on the reference map, i.e., $\Omega = \{ x \in \mathbb{R}^2 \mid x \in \bigcup_{i=1}^p P_i \}$, where it $p$ is the number of detected building polygons in the reference map. The reference map and detected building polygons are shown in Fig.~\ref{fig:refmap}.

Assume that the building polygons $P_i$ are pairwise disjoint with a positive minimum separation distance. 
The neighborhoods $U_i$ are chosen once so that 
$\operatorname{diam}(U_i) \leq \min_{i \ne j} \operatorname{dist}(P_i, P_j)$
Consequently, for every reference vertex $x^*$, $U_i(x^*)$ intersects only the polygon $P$ containing $x^*$. It follows that $w_i(x^*) = m( \Omega \cap U_i(x^*)) = m ( P \cap U_i(x^* ))$.

\begin{figure}[htbp!]
    \centering
    \includegraphics[width=0.95\linewidth]{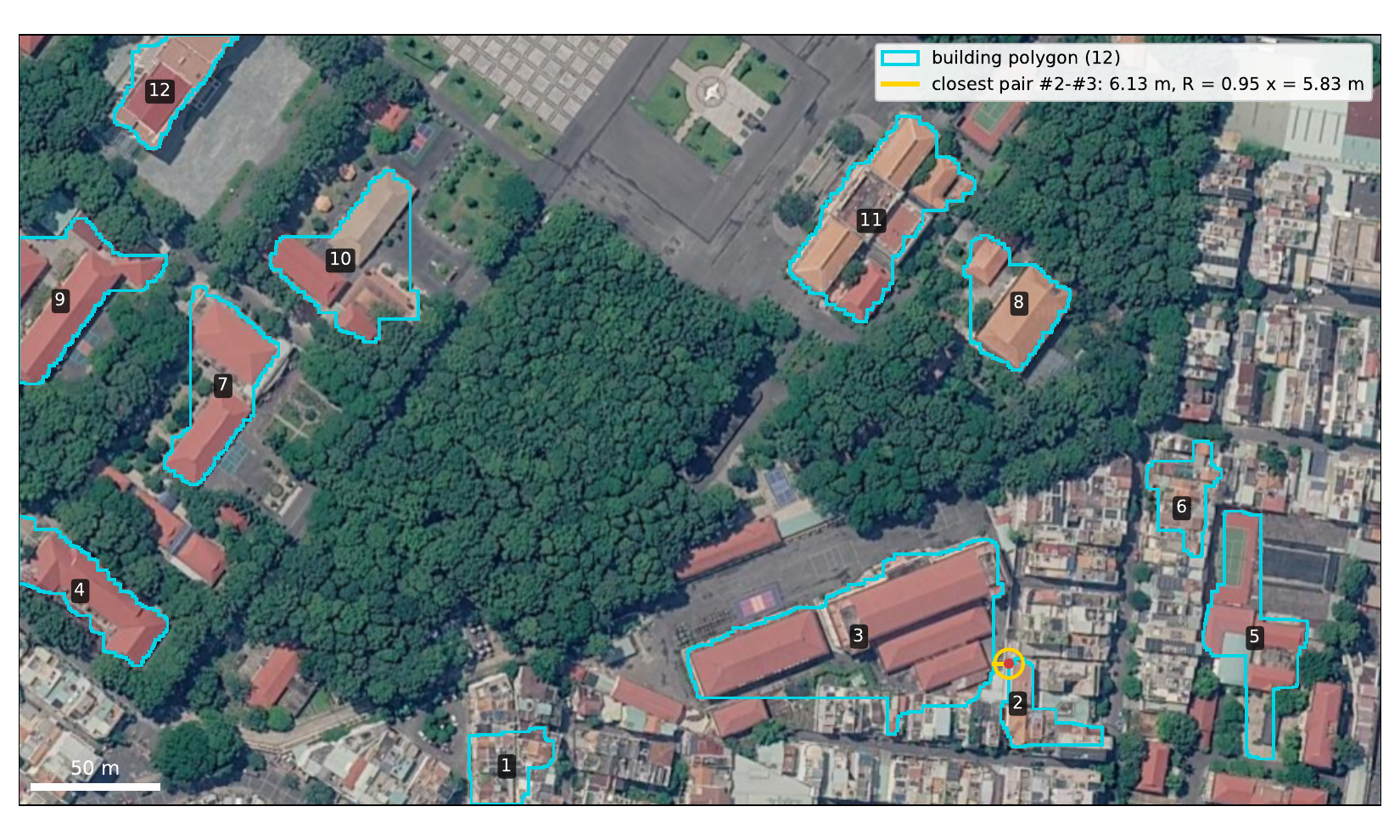}
    \caption{Reference map from satellite imagery near Gia Dinh Park, Ho Chi Minh City, with the 12 building polygons used in Examples~\ref{ex1:2D-Nr} and~\ref{ex3.3}. The yellow segment is the smallest distance from an extreme vertex of one polygon to another polygon (6.13\,m, buildings 2 and 3); the circle has radius $R=0.95\times 6.13=5.83$\,m. 
}
    \label{fig:refmap}
\end{figure}

We use Equation \eqref{1.3} to extract features for the reference map and the aerial images.  Let $x^*$ be a vertex of the polygon $P \subset \Omega$. Let $f = 1$ and take $\mathcal{O} := \emptyset$; then, by definition, $V(x^*)$ is the interior of $\Omega$. We set the parameters $N_r$ and $N_\theta$ such that $N_r = n$ and $N_\theta = 2^k$, where $n, k \in \{3, 4, 5\}$.
In this configuration, each $U_i(x^*)$ in \eqref{1.3} corresponds to an angular sector around $x^*$. Then $w_i (x^*) = \int_{\Omega}f_{x^*}\chi_{V(x^*)\cap U_i(x^*) }dm = \int_{\Omega} \chi_{ \operatorname{int} (\Omega)\cap U_i(x^*) }dm$, which is the area of the intersection between the partition \( U_i(x^*) \) and the building polygons of $\Omega$ in the reference map. As a result, the feature set computed using the method of Ouyang et al.~\cite{OUYANG20241} when the maximum radius of $U_i(x^*)$ is less than or equal to the minimum distance between building polygons exactly aligns with the components calculated in \eqref{1.3}. 
The polygons are extracted from the reference map with one threshold and one minimum area (Fig.~\ref{fig:refmap}), which gives 12 buildings. Each building polygon is the connected orthogonal convex hull (COCH) of its contour points, computed with the modified Graham scan of~\cite{an2021och}. The COCH is an $(x,y)$-polygon whose convex vertices are its extreme points, which belong to the contour, while its reflex vertices are the corners of the staircases between them~\cite{an2021och}. 
 The shape vector is computed at the extreme vertices only, so every $x^*$ is a point of the extracted contour and not a corner created by the hull. 
The radius is $R=0.95\,d_{\min}=5.83$\,m, where $d_{\min}=6.13$\,m is the smallest distance from an extreme vertex of one polygon to another polygon, so the condition above holds.
Figure~\ref{fig:sectors_polygon} depicts the construction of polygons and the partitioning of the neighborhood around point $x^*$.
\begin{figure}[ht!]
    \centering
        \centering
        \includegraphics[width=\linewidth]{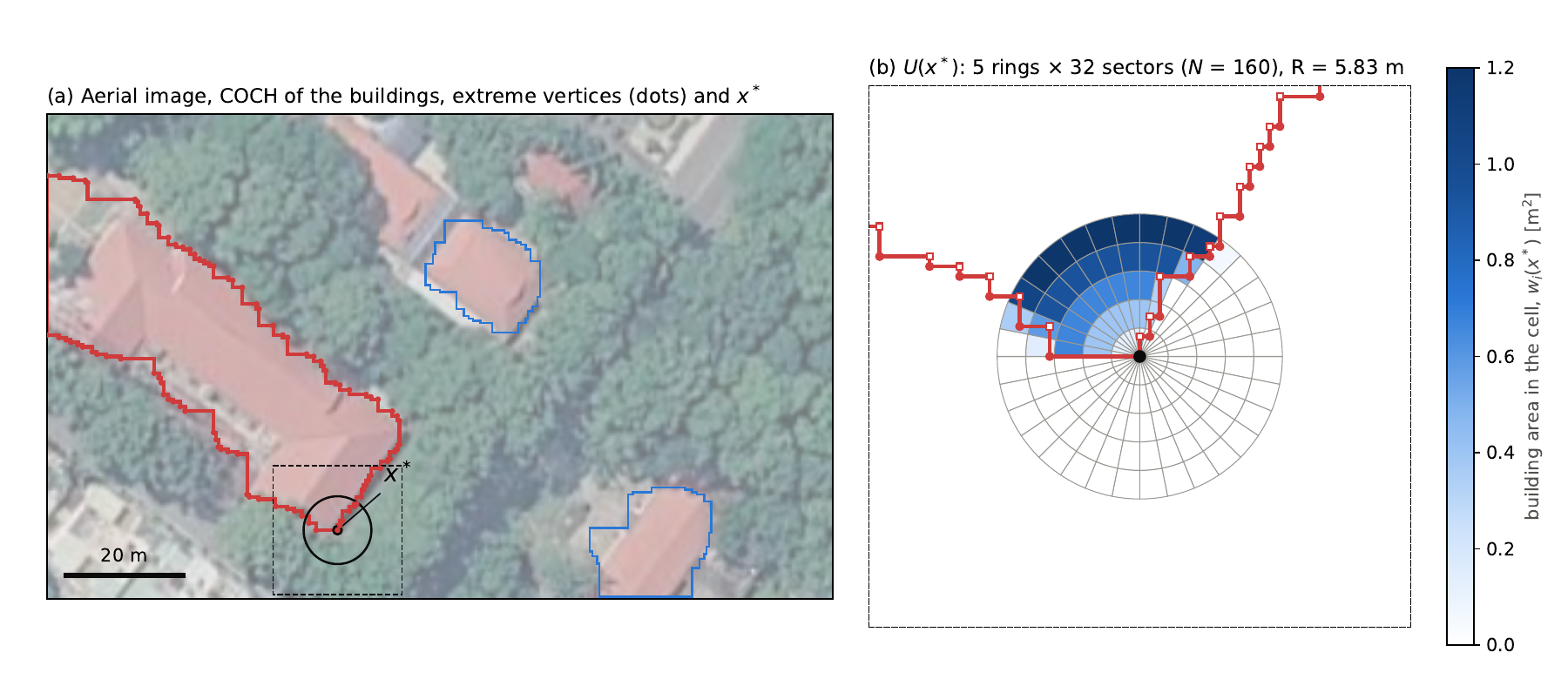} 
    \caption{Descriptor construction. (a) Aerial test image 4 with the COCH of the extracted buildings; the dots are the extreme vertices of building 4 (red), and $x^*$ is one of them; the dashed square is shown enlarged in (b). (b) The disk $U(x^*)$ of radius $R=5.83$\,m divided into $N_r=5$ rings and $N_\theta=32$ sectors ($N=160$ cells); the colour of a cell is its component $w_i(x^*)$, the building area inside the cell. Dots: extreme vertices; open squares: reflex vertices of the COCH, not used. 
}
    \label{fig:sectors_polygon}
\end{figure}

To study the effect of $n$ and $k$, one aerial test image of $330\times 204$ pixels is cut from the reference map around each of the 12 buildings, and each image is processed for the 9 pairs $(n,k)$. The buildings in an aerial image are extracted with a lower threshold and a smaller minimum area than in the reference map, so that the aerial and the reference polygons differ as they would for two different sensors. An aerial building is used as a query when it overlaps a reference building (intersection over union at least 0.5 after the true shift) and has at least three extreme vertices whose disk $U(x^*)$ lies inside the image. 
 This gives 12 queries in the 12 images: building 2 has no such vertex in its image, and the image of building 11 also contains building 8.
Candidates are selected with one rule for every $(n,k)$. For two vertices $v,u$ we use $d_N(v,u)=\sum_{i=1}^{N}|w_i(v)-w_i(u)|$, which is $\|R_N(g_v-g_u)\|_{L^1}$ in the notation of Section~\ref{Consistency}. When a partition is refined, Lemma~\ref{lem:contraction} gives that $d_N(v,u)$ cannot decrease, because the coarse cell averages are averages of the fine ones. An aerial vertex is used only if its disk $U(x^*)$ lies inside the aerial image, as required in Theorem~\ref{thm:refinement}. A reference building $o$ is a candidate for an aerial building $q$ if at least half of the valid vertices $v$ of $q$ have a vertex $u$ of $o$ with $d_N(v,u)\le\varepsilon$. The tolerance $\varepsilon=32.0$\,px$^2$ (5.0\% of the disk area) is the same for all $(n,k)$; it is the smallest value for which the true building stays among the candidates of every query at every $(n,k)$, and it was calibrated on the same test images. 
 With a fixed $\varepsilon$, the candidate set can only shrink when the partition is refined in a nested way, which is the case for $k\to k+1$ (every sector is halved); for $n\to n+1$ the ring radii change and the partitions are not nested. The candidates are then passed to the fine matching step, for instance the correlation scan of~\cite{OUYANG20241}; here the building with the most votes is taken as the best match, and the position is the median shift between its matched vertices and those of the query. The results for every test image are listed in Table~\ref{tab:results}.

\begin{table}[htbp]
\centering
\caption{Candidates for every query of Example~\ref{ex1:2D-Nr} at the coarsest and the finest partition. Best: building with the most votes; error: distance between the estimated and the true image centre at $(5,5)$.}
\label{tab:results}
\begin{tabular}{cccccc}
\hline
Image & Building & Candidates, $(3,3)$ & Candidates, $(5,5)$ & Best & Error (m) \\
\hline
1 & 1 & 1, 3 & 1, 3 & 1 & 0 \\
3 & 3 & 3, 12 & 3 & 3 & 0 \\
4 & 4 & 4, 7, 8, 9, 11 & 4, 7, 8 & 4 & 0 \\
5 & 5 & 5 & 5 & 5 & 0 \\
6 & 6 & 5, 6, 11 & 5, 6 & 5 & 62.65 \\
7 & 7 & 4, 7, 8, 9, 11 & 4, 7, 8, 9, 11 & 7 & 0 \\
8 & 8 & 4, 7, 8, 11 & 4, 7, 8, 11 & 8 & 0 \\
9 & 9 & 3, 4, 7, 8, 9, 11, 12 & 4, 7, 8, 9, 12 & 9 & 0 \\
10 & 10 & 10, 11 & 10, 11 & 10 & 0 \\
11 & 8 & 8 & 8 & 8 & 0 \\
11 & 11 & 8, 10, 11 & 10, 11 & 11 & 0 \\
12 & 12 & 4, 7, 8, 9, 11, 12 & 4, 7, 8, 9, 11, 12 & 12 & 0 \\
\hline
\end{tabular}
\end{table}

\begin{figure}[htbp]
    \centering
    \includegraphics[width=1.0\textwidth]{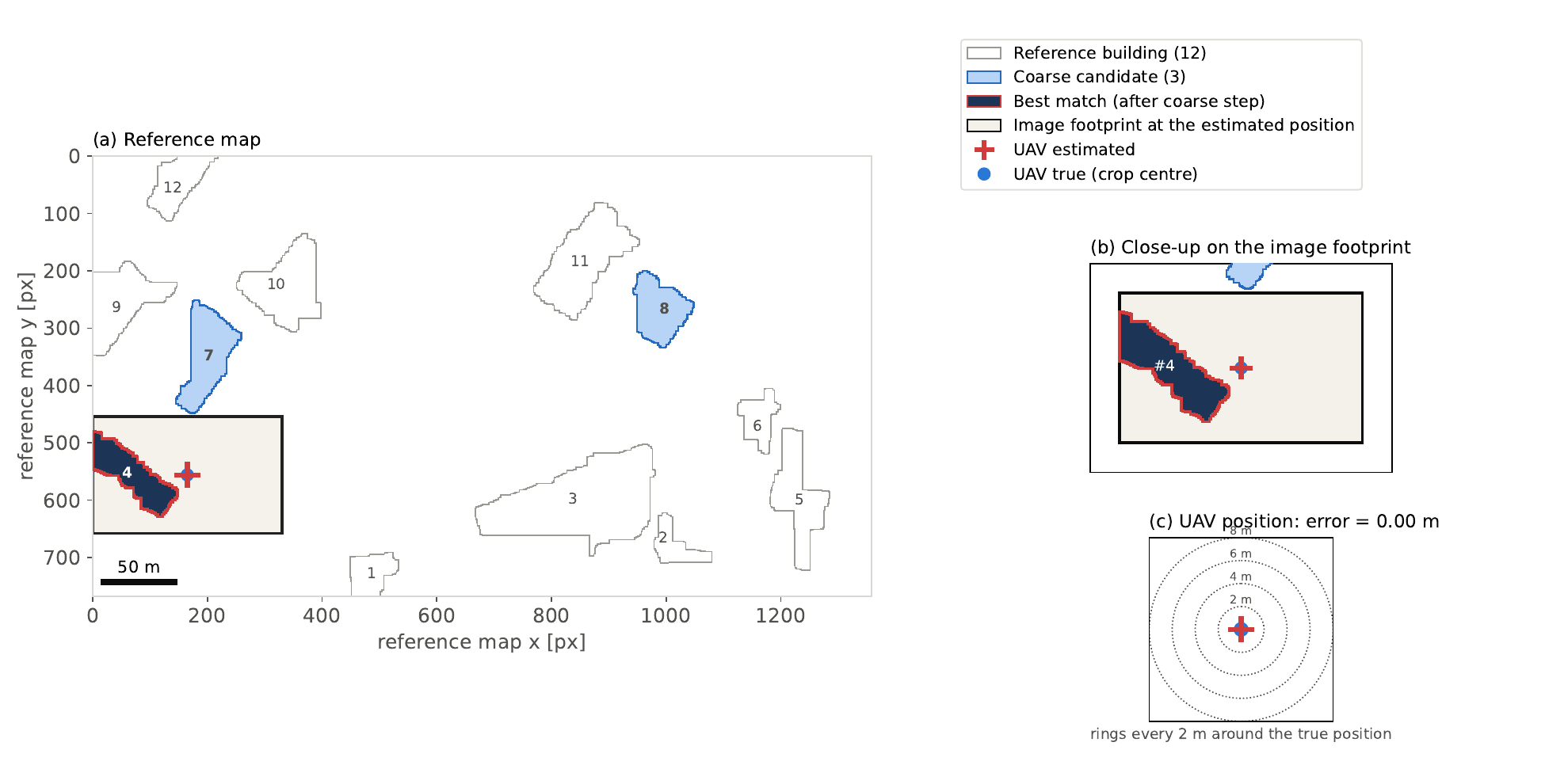}
    \caption{Localization with test image 4 at $(n,k)=(5,5)$. (a) Reference map: the three candidates (light blue, the best match dark: building 4) and the image footprint placed at the estimated position. 
 (b) Close-up on the footprint. (c) Estimated and true image centres.}
    \label{fig:multi_config_analysis}
\end{figure}

In Fig.~\ref{fig:multi_config_analysis}, building 4 has five candidates at $(3,3)$ and three at $(5,5)$; buildings 9 and 11 are removed by the finer partition. The best match is correct for 11 of the 12 queries at every $(n,k)$. The exception is building 6: its aerial polygon differs clearly from the reference polygon (intersection over union 0.69), and it is matched to building 5, with a position error of 62.65\,m at $(5,5)$. 
 Building 6 stays among the candidates, so a fine matching step can still recover it. For the correct matches the error is zero because the aerial images are cut from the reference map, so the matched vertices give the exact shift; this measures the matching, not the accuracy of a real flight. 
The averages over all test images are given in Table~\ref{tab:summary_candidates}. 

\begin{table}[htb!]
\centering
\caption{Average number of candidates in Example~\ref{ex1:2D-Nr} (12 test images, 12 queries, 12 reference buildings).}
\label{tab:summary_candidates}
\begin{tabular}{lccc}
\hline
Parameters & $k=3$ & $k=4$ & $k=5$ \\ \hline
$n=3$ & 3.42 & 3.25 & 3.08 \\
$n=4$ & 2.92 & 2.83 & 2.83 \\
$n=5$ & 2.92 & 2.83 & 2.83 \\ 
\hline
\end{tabular}
\end{table}
Table~\ref{tab:summary_candidates} shows that the average number of candidates never increases with $k$, as the nested-partition argument above predicts, and in this example it does not increase with $n$ either; it falls from 3.42 at $(n,k)=(3,3)$ to 2.83 at $(5,5)$, and the rows $n=4$ and $n=5$ coincide. The true building is among the candidates for every query and every $(n,k)$. The reduction is moderate: from $(3,3)$ to $(5,5)$ the median distance to the true building grows from 9.3 to 10.6\,px$^2$ and the median distance to the other buildings from 47.8 to 49.3\,px$^2$. 
When every COCH vertex is used instead, with the same rule and its own tolerance (35.1\,px$^2$), the averages are larger at every $(n,k)$ and fall from 4.25 to 3.42. With $R=5.83$\,m the disk covers only the neighbourhood of a corner, and the difference between the two segmentation thresholds limits what the finer partition can add.
\end{example}
\begin{example}\label{ex3.3}
As in Example~\ref{ex1:2D-Nr}, let $\Omega$ be the union of finitely many pairwise disjoint building polygons and set $f=1$ on $\Omega$. The neighborhoods $U_i(x^*)$ are chosen with radius $R$ not exceeding the minimum separation between distinct building polygons. Consequently, for every reference vertex $x^*$, the set $U_i(x^*)$ intersects only the polygon $P$ containing $x^*$.

We now introduce a no-fly zone $\mathcal{O}$ (a polygon obstacle) such that $\mathcal{O}$ is disjoint from all polygons of $\Omega$. Therefore, the obstacle $\mathcal{O}$ does not affect the local intersection inside $U_i(x^*)$; in particular, when $U_i(x^*)$ contains $x^*$ we have $V(x^*) \cap U_i(x^*) = P \cap U_i(x^*)$, hence $w_i(x^*) = m(P \cap U_i(x^*))$, and the resulting components remain identical to those computed in \eqref{1.3}.
The no-fly zone is treated as an obstacle: it is included when the radius is computed, its area is not added to the shape vector, and a test image that meets it is not used, since the UAV cannot fly there. No building meets $\mathcal{O}$, and the smallest distance is still between buildings 2 and 3, so $R=5.83$\,m as in Example~\ref{ex1:2D-Nr} (Fig.~\ref{fig:refmap-nfz}). The images of buildings 10 and 11 meet $\mathcal{O}$ and are removed, which leaves 10 images and 9 queries. With the same tolerance rule, the average number of candidates falls from 3.89 at $(3,3)$ to 3.22 at $(5,5)$ and never increases with $k$; 
 the true building is always among the candidates, and the best match is correct for 8 of the 9 queries (the exception is again building 6). The no-fly zone therefore changes the set of usable images but not the behaviour of the descriptor, as the argument above predicts.
\begin{figure}[!htbp] 
    \centering
    \includegraphics[width=0.95\linewidth]{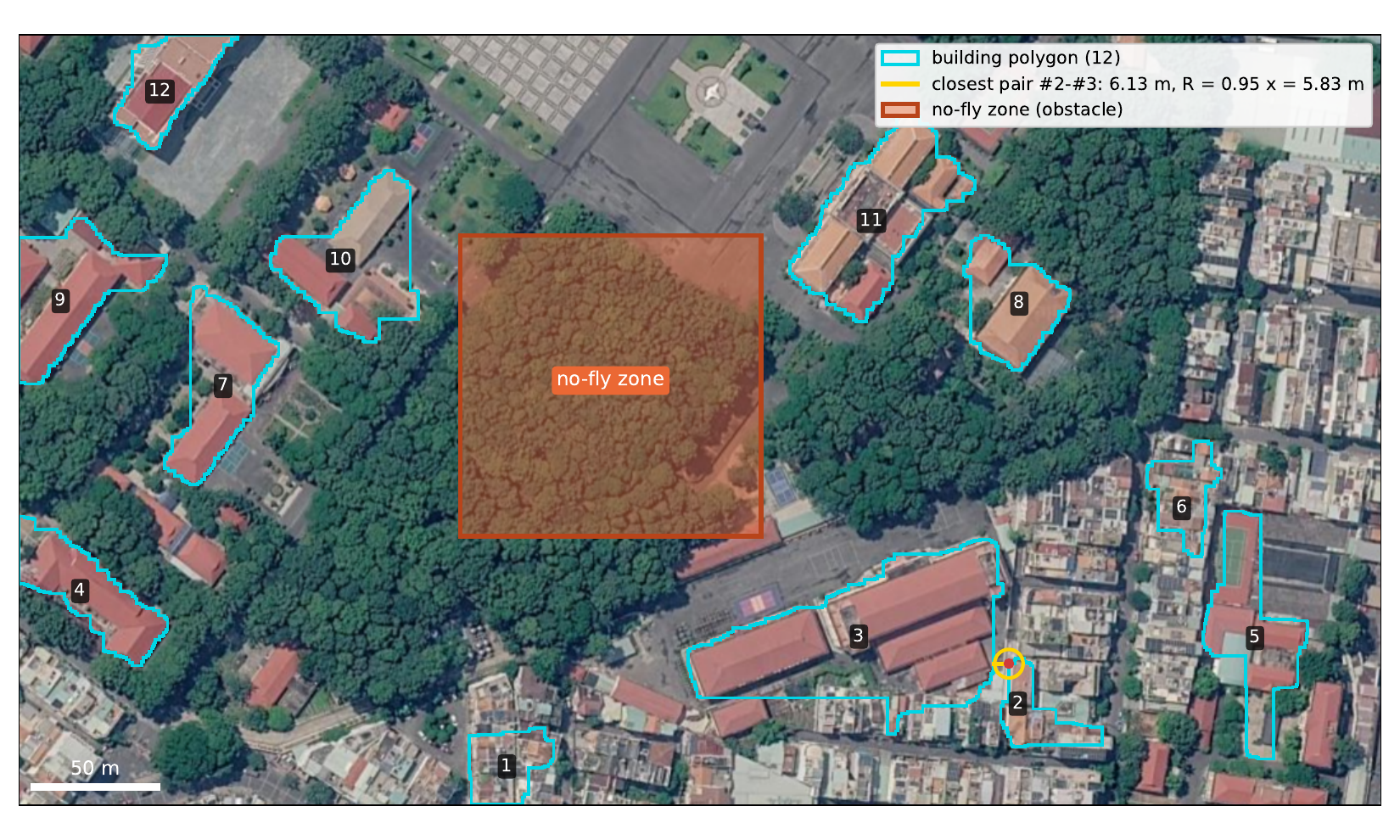}
    \caption{Reference map with a no-fly zone $\mathcal{O}$ disjoint from the 12 buildings; the radius is $R=5.83$\,m, fixed by buildings 2 and 3 as in Fig.~\ref{fig:refmap}.}
    \label{fig:refmap-nfz}
\end{figure}
\end{example}

\FloatBarrier 
\section{Refinement consistency and discriminability}
\label{Consistency}
The shape vector $W(x^*)$ in \eqref{1.3} is defined via an exact Lebesgue integral. In practice only a finite partition $\{U_i\}_{i=1}^N$ of fixed size $N$ is used, and the natural question is how the descriptor behaves as this partition is refined. We show that refinement drives the cell-averaged descriptor toward the exact shape density and, more importantly for map matching, guarantees eventual discrimination between distinct configurations.

\begin{definition}[Refining sequence of partitions]\label{def:refining}
Fix $x^*\in\Omega\setminus \mathcal{O}$ with $U(x^*)\subset\Omega$. A sequence $\{\mathcal P^N\}_{N\in\mathbb N}$, where $\mathcal P^N=\{U_1^N,\dots,U_N^N\}$ is a partition of $U(x^*)$ into pairwise disjoint, Lebesgue measurable cells with $m(\partial U_i^N)=0$ and $m(U_i^N) > 0$ for every $i$ (the latter ensures that the cell average in Definition \ref{def-RN} is well defined), is called a \emph{refining sequence} if $\delta_N := \max_{1\le i\le N} \operatorname{diam}(U_i^N) \to 0$ as $N\to\infty$.
\end{definition}

\begin{definition}[Cell-average reconstruction]
\label{def-RN}
Let $\mathcal{P}^N=\{U_1^N,\ldots,U_N^N\}$ be a partition of $U(x^*)$ with $m(U_i^N)>0$ for all $i$. For $g\in L^p(U(x^*))$, $1\leq p<\infty$, the cell-average reconstruction operator $R_N:L^p(U(x^*))\to L^p(U(x^*))$ is
\[
R_Ng := \sum_{i=1}^N \Bigl(\frac{1}{m(U_i^N)}\int_{U_i^N}g\,dm\Bigr)\chi_{U_i^N},
\]
so that $R_Ng$ is constant on each cell $U_i^N$ and equals there the average of $g$ over $U_i^N$.
\end{definition}

\begin{lemma}\label{lem:contraction}
For every $N$ and every $1\le p<\infty$, the map $R_N: L^p(U(x^*)) \to L^p(U(x^*))$ is linear and satisfies $\|R_N g\|_{L^p} \le \|g\|_{L^p}$ for all $g\in L^p(U(x^*))$.
\end{lemma}

\begin{proof}
Linearity follows from linearity of the integral. Jensen's inequality for $t\mapsto|t|^p$ and the normalized measure $m(\cdot)/m(U_i^N)$ on $U_i^N$ gives
\[
\int_{U_i^N} |R_N g|^p\,dm = m(U_i^N)\Bigl|\frac{1}{m(U_i^N)}\int_{U_i^N} g\,dm\Bigr|^p \le \int_{U_i^N} |g|^p\,dm .
\]
Summing over $i$, since $\{U_i^N\}$ partitions $U(x^*)$ up to the null sets $\partial U_i^N$, gives $\|R_Ng\|_{L^p}^p\le \|g\|_{L^p}^p$.
\end{proof}

\begin{theorem}[Refinement consistency in $N$]
\label{thm:refinement}
Let $x^*\in\Omega\setminus \mathcal{O}$ be such that $U(x^*)\subset\Omega$ is bounded (as in Section~\ref{sec:theory}, $U(x^*)=x^*+U$ with $U$ open and bounded, e.g. $U=B(0,R)$). Let $\{\mathcal P^N\}_{N\in\mathbb N}$ be a refining sequence of partitions of $U(x^*)$ in the sense of Definition~\ref{def:refining}, and let $1\le p<\infty$. Then $\|R_N g - g\|_{L^p(U(x^*))} \to 0$ as $N\to\infty$ for every $g\in L^p(U(x^*))$. In particular this applies to $g=g_{x^*}=f_{x^*}\chi_{V(x^*)}$ whenever $f\in L^p(\overline\Omega-\overline\Omega)$; no continuity of $f$ is needed.
\end{theorem}

\begin{proof}
Fix $\varepsilon>0$ and write $\|\cdot\|_p$ for the norm of $L^p(U(x^*))$. Extend $g$ by zero outside $U(x^*)$ to $\tilde g\in L^p(\mathbb{R}^d)$. Since $C_c(\mathbb{R}^d)$ is dense in $L^p(\mathbb{R}^d)$ for $1\le p<\infty$ \cite[Theorem 3.14]{rudin1987real}, there is $\varphi\in C_c(\mathbb{R}^d)$ with $\|g-\varphi\|_p\le\|\tilde g-\varphi\|_{L^p(\mathbb{R}^d)} < \varepsilon/3$; this needs no compactness of $U(x^*)$. By linearity of $R_N$ and Lemma~\ref{lem:contraction}
, $\|R_N g - R_N\varphi\|_p\le \|g-\varphi\|_p < \varepsilon/3$, and the triangle inequality gives
\begin{equation}
\|R_N g - g\|_p \le \|R_N g - R_N\varphi\|_p + \|R_N\varphi-\varphi\|_p + \|\varphi-g\|_p < \frac{2\varepsilon}{3} + \|R_N\varphi-\varphi\|_p. \tag{$*$}
\end{equation}
Since $\varphi$ is continuous with compact support, it is uniformly continuous on $\mathbb{R}^d$, with a modulus $\omega_\varphi(\delta)\to 0$ as $\delta\to 0^+$. 
For $x\in U_i^N$ we have $|x-y|\le\operatorname{diam}(U_i^N)\le\delta_N$ for all $y\in U_i^N$, hence
\[
|R_N\varphi(x)-\varphi(x)| \le \frac{1}{m(U_i^N)}\int_{U_i^N}|\varphi(y)-\varphi(x)|\,dm(y)\le \omega_\varphi(\delta_N)
\]
for a.e. $x\in U(x^*)$, and $\|R_N\varphi-\varphi\|_p^p\le m(U(x^*))\,\omega_\varphi(\delta_N)^p \to 0$ because $m(U(x^*))<\infty$ and $\delta_N\to0$. Choosing $N_0$ with $\|R_N\varphi-\varphi\|_p < \varepsilon/3$ for $N\ge N_0$, $(*)$ gives $\|R_N g - g\|_p < \varepsilon$ for $N\ge N_0$. Finally, for $g=f_{x^*}\chi_{V(x^*)}$ with $f\in L^p(\overline\Omega-\overline\Omega)$, we have $f_{x^*}\in L^p(\Omega)$ (Proposition~\ref{Prop.2.9}) and $0\le\chi_{V(x^*)}\le1$, so $g\in L^p(U(x^*))$.
\end{proof}

\begin{corollary}[Eventual discrimination]\label{cor:discrimination}
Let $\{\mathcal P^N\}$ be a refining sequence of partitions of $U(x^*)$ and let $g_1,g_2\in L^1(U(x^*))$ be two shape densities (e.g. $g_\ell = f_{x^*}\chi_{V_\ell(x^*)}$ arising from two obstacle configurations $\mathcal{O}_1,\mathcal{O}_2$, or from two candidate points $x_1^*,x_2^*$ via a common local chart) with $m(\{x\in U(x^*): g_1(x)\ne g_2(x)\}) > 0$. Then there exists $N_0\in\mathbb N$ such that $W^N(g_1) \ne W^N(g_2)$ for all $N\ge N_0$; that is, along a sufficiently refined partition the shape vectors of the two configurations differ.
\end{corollary}

\begin{proof}
Let $h:=g_1-g_2$, so $\|h\|_{L^1}>0$. If $W^{N_k}(g_1)=W^{N_k}(g_2)$ along a subsequence $N_k\to\infty$, then $\int_{U_i^{N_k}} h\,dm=0$ for every cell, i.e. $R_{N_k} h \equiv 0$, and $\|R_{N_k}h - h\|_{L^1} = \|h\|_{L^1} > 0$ for every $k$. This contradicts Theorem~\ref{thm:refinement} with $p=1$.
\end{proof}

\section{Conclusion}
\label{sec:conclusion} 
We defined a shape vector for map matching in GPS-denied UAV localization. Each
component is the Lebesgue integral of a weight function over the part of a
partition cell that is visible from $x^*$. The definition does not depend on a
polygonal approximation. With $f\equiv1$, and a largest ring radius not
exceeding the minimum distance between building polygons, it reduces to the
uniform-weight polygon descriptor of~\cite{OUYANG20241}. 

\paragraph{Strengths}
The properties of the descriptor are proved. Lower semicontinuity, continuity,
local Lipschitz continuity and $L^p$ bounds of $x^*\mapsto W(x^*)$ follow from
two hypotheses (Definitions~\ref{def1.1} and~\ref{Def1.4}), and both hold at
every admissible point when the environment and the obstacles are finite unions
of polygons (Propositions~\ref{prop:CO} and~\ref{prop:Lip}), which is the form of
the reference map in our experiments. Theorem~\ref{thm:refinement} shows that the
cell-averaged descriptor converges to the exact shape density as the partition
is refined, and Corollary~\ref{cor:discrimination} shows that two configurations
that differ on a set of positive measure are eventually distinguished. In the
experiments near Gia Dinh Park, with one tolerance for every partition, the
average number of matching candidates never increases with $N_\theta$ and falls
from 3.42 to 2.83 between the coarsest and the finest setting, with the true 
building always among the candidates (Table~\ref{tab:summary_candidates}).
Example~\ref{ex2:2D} shows that the weight matters: a radial decay weight
separates two obstacle configurations that the uniform weight maps to the same
vector.

\paragraph{Limitations}
The Lipschitz constant in Proposition~\ref{prop:Lip} grows like $MD^2/d_0(x^*)$,
so the bound becomes weak near obstacles and for maps with many vertices.
Theorem~\ref{thm:refinement} does not say how fine the partition must be before
two given configurations are separated. The experiments use static aerial
imagery and a reference map of about ten buildings; they do not measure the
effect of segmentation errors, and they do not compare the descriptor with
learned geo-localization features such as~\cite{wang2022each,dai2024vision}. The
angular sectors are fixed in the map frame, so the observation must first be
rotated into that frame, for example with a heading estimate.

\paragraph{Using the framework}
The descriptor can be computed from building polygons produced by any
segmentation method, for example PolyR-CNN~\cite{jiao2024polyrcnn}, and stored
in a nearest-neighbour index such as FLANN~\cite{muja2014scalable}. A user
chooses three things: the partition, which may be any partition whose cells
satisfy $m(\partial U_i)=0$; the weight $f$, which must be Lipschitz for the
continuity results and only needs to lie in $L^p$ for the refinement theorem;
and the refinement level, which in our experiments can be raised until one
candidate remains. Authors of other descriptors can reuse the proof strategy:
once continuous observability and Lipschitz continuity of the visibility map in
the symmetric-difference measure are verified, all results of
Section~\ref{sec:theory} apply.

\paragraph{Future work}
Four extensions remain open. The polygonal assumption could be relaxed to
piecewise-$C^1$ boundaries, which would cover curved structures and vegetation
masks. A quantitative version of Corollary~\ref{cor:discrimination} would relate
the partition size needed for discrimination to a measure of separation between
shape densities and would give a stopping rule for refinement. Rotation
invariance could be obtained by aligning the partition with a heading estimate,
or by forming combinations of components that do not change under rotation, as
Hu did for moments~\cite{hu1962visual}. Finally, the method should be tested on
live flight data with segmentation noise and a larger reference map, and
compared with cross-view retrieval methods~\cite{zheng2020university,wang2024muse}
and with visual--inertial systems that use satellite imagery such as
GeoVINS~\cite{li2025geovins}.

\section*{Acknowledgments}
{\sloppy \noindent The authors gratefully acknowledge the research program entitled ``UAV Self-Localization and Navigation without GPS'' of Vietnam National University Ho Chi Minh City.\par} 
\section*{Declaration of competing interest} 
We confirm that no conflict of interest could have influenced the research process and the results reported in the manuscript.
\section*{Data availability} 
The code and data of Examples~\ref{ex1:2D-Nr} and~\ref{ex3.3} (reference map, no-fly zone, test-image offsets, feature extraction and matching scripts, and the results in Tables~\ref{tab:results} and~\ref{tab:summary_candidates}) are available at \url{https://github.com/dungta84/Feature_1_3_UAV_nonGPS_with_nonfly_zone}.
\bibliographystyle{elsarticle-num} 
\bibliography{references}
\end{document}